\documentclass[letterpaper]{article} % DO NOT CHANGE THIS
\usepackage[preprint]{aaai2027}
\usepackage[hyphens]{url}  % DO NOT CHANGE THIS
\usepackage{graphicx} % DO NOT CHANGE THIS
\usepackage{natbib}  % DO NOT CHANGE THIS AND DO NOT ADD ANY OPTIONS TO IT
\usepackage{caption} % DO NOT CHANGE THIS AND DO NOT ADD ANY OPTIONS TO IT
\usepackage{booktabs}
\usepackage{colortbl}
\usepackage{amsmath,amssymb,amsthm}
\usepackage{tikz}
\usetikzlibrary{arrows.meta,positioning,calc}

\pdftrailerid{}
\newtheorem{proposition}{Proposition}
\newtheorem{decomposition}{Decomposition}
\newtheorem{definition}{Definition}

\newcommand{\Uoff}{U}
\newcommand{\Lon}{L}
\newcommand{\Def}{D}
\newcommand{\env}[1]{\emph{#1}}
\definecolor{cOrange}{HTML}{EB6834}
\definecolor{cBlue}{HTML}{2A78D6}
\definecolor{cMag}{HTML}{B0256F}
\definecolor{cInk}{HTML}{52514E}
\definecolor{rowBg}{HTML}{F4F6F9}

\title{When Offline Evaluation Picks the Wrong In-Context Agent}
\author{Bahiskara Ananda Arryanto}
\affiliations{Universitas Pembangunan Nasional ``Veteran'' Jawa Timur, Surabaya, Indonesia\\
bahiskara.ananda@gmail.com}

\begin{document}

\maketitle

\begin{abstract}
Agents that learn in context, including AI scientists, are often evaluated offline, where each candidate reads a fixed history collected by someone else and is scored on its next decision. Once deployed, however, it must act in closed loop and read its own trajectories. We ask when such fixed-history evaluation still picks the best deployed agent, and show that it can fail even when its rankings look highly reliable. Offline tests measure how well an agent uses given evidence, not whether it collects informative evidence or reads its own noisy histories accurately. We formalize this closed-loop gap, split it into missing evidence and misread evidence, and bound it by how far the agent's own histories diverge from the logged ones. Across four settings, offline selection can fail under identifiable conditions. In one of three BoxingGym environments (\env{peregrines}), the LLM picked by our fixed-history variant (Qwen3 32B) incurs 1.7 times the error of the online pick (Phi-4) on 300 new tasks for this pair. In a constructed Dark Room task, an offline-picked Decision-Pretrained Transformer loses 0.51 more (0--1 scale) because it rarely explores the rare-goal region (7\% of rare tasks). Fine-tuned LLMs on fault localization show a 0.24 gap across all six seeds, though below the corrected significance bar. By contrast, 15 off-the-shelf open LLMs and a bandit pool show no failure (gaps at most 0.03). Replaying an adaptive online check, successive halving at 10\% of full online evaluation cost, avoids the fault-localization failure and picks a near-best agent.
\end{abstract}

\section{Introduction}
\label{sec:intro}

Autonomous research agents must decide which experiments to run. Benchmarks for these agents span static datasets \citep{chen2025scienceagentbench}, staged suites \citep{huang2023mlagentbench,starace2025paperbench}, and closed-loop simulators where agents design their own experiments \citep{jansen2024discoveryworld,gandhi2025boxinggym}. Many of these agents learn in context by conditioning on past actions and observations, including decision-pretrained transformers (DPT) \citep{lee2023dpt}, algorithm-distillation models \citep{laskin2023ad}, and large language model (LLM) agents \citep{krishnamurthy2024explore}. Because interactive evaluation is expensive and requires running the environment for every candidate, one can instead score the next decision on histories supplied by an independent collector (the \emph{logger}) \citep{lee2023dpt,berkes2026spice,harris2025explore}. We call this \emph{fixed-history} evaluation, or \emph{offline} throughout. Sandbox rollouts in which the candidate chooses experiments count as closed-loop (\emph{online}), even before deployment.

\begin{figure}[t]
\centering
\includegraphics[width=\columnwidth]{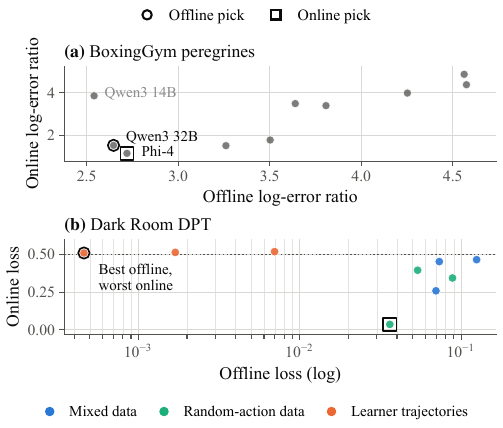}
\caption{The best agent offline can perform poorly online. (a) On BoxingGym \env{peregrines} (10 LLMs, 60 test tasks), the offline pick Qwen3 32B (circle) has a geometric mean error ratio of 1.7 relative to the online pick Phi-4 (square) on 300 fresh tasks. Qwen3 14B (grey) scores best offline but was not selected on validation. (b) On Dark Room (9 DPT candidates, 5-seed means), the offline pick fails nearly every rare task (dotted line) despite near-zero offline loss.}
\label{fig:teaser}
\end{figure}

Suppose we screen checkpoints on shared logs before paying for interactive trials. This raises a central evaluation question, namely \textbf{\emph{when does an offline test still pick the agent that performs best online?}} We show that offline selection can fail under identifiable conditions, even when the test appears statistically reliable (Figure~\ref{fig:teaser}).

\paragraph{Two ways fixed histories can mislead.} Consider an agent trained in a grid world where the goal is almost always on the left. Once deployed, it rarely walks right, so it usually fails when a rare goal appears there. Yet an offline test whose logged history already explores the right side does the searching for it, giving the agent a near-perfect score. A second agent, trained only to predict answers from clean logged histories, may explore adequately online yet misread the noisier trajectories its own actions produce. The first agent suffers from \emph{missing evidence} (poor exploration) and the second from \emph{misread evidence} (covariate shift in reading its own history).

\begin{figure}[t]
\centering
\includegraphics[width=\columnwidth]{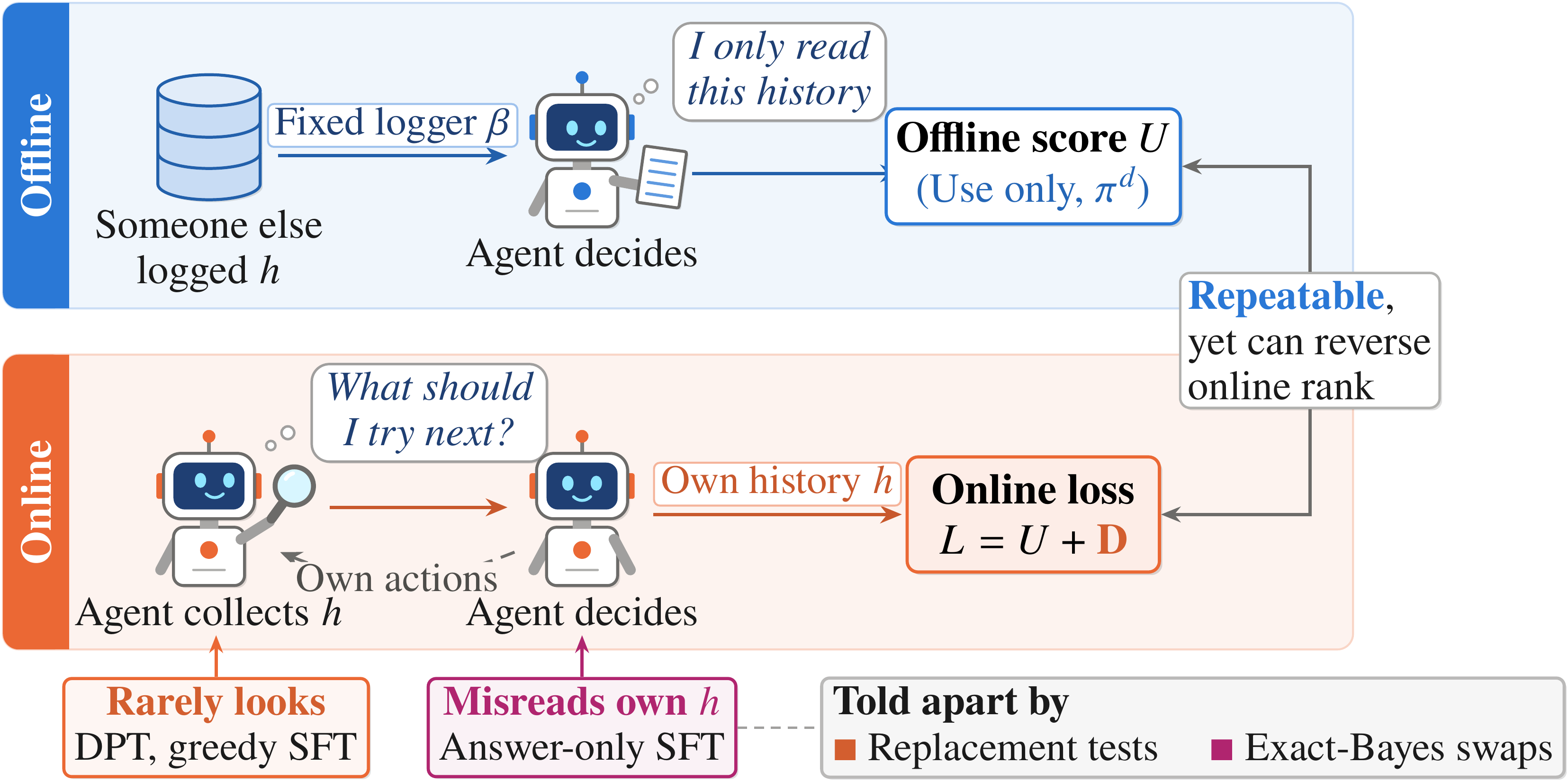}
\caption{Offline evaluation vs.\ closed-loop deployment. Offline, a fixed logger supplies history $h$ and only the final decision is scored ($\Uoff$). Online, the agent must choose its own actions, introducing a closed-loop gap $\Def$ from either missing evidence (orange, never collected) or misread evidence (magenta, collected then misread).}
\label{fig:concept}
\end{figure}

As Figure~\ref{fig:concept} illustrates, offline evaluation isolates \emph{evidence use} (whether an agent draws the right conclusion from a given history), while deployment requires both \emph{evidence collection} and evidence use on self-collected histories \citep{chaloner1995bed}. Evaluating a policy on another collector's state distribution is well known to mislead in imitation learning \citep{ross2011dagger}, sequence modeling \citep{bengio2015scheduled}, and autonomous driving \citep{codevilla2018offline}. We bring this insight to model selection for in-context agents, decomposing the online gap into missing and misread evidence, bounding when offline selection is safe, and showing how the choice of logger controls failure.

\paragraph{Reliability and validity.} In benchmark design, \emph{reliability} measures whether a test gives consistent rankings across task splits, whereas \emph{validity} measures whether it ranks agents by true deployment performance \citep{messick1995validity,raji2021everything}. We show that these come apart for offline agent benchmarks. Even when split-half rank reliability exceeds 0.90, offline and online rankings can invert. The ranking reverses whenever the offline winner loses more from acting on its own histories (relative to the logger's) than it gained over rivals offline (Proposition~1 and Proposition~2).

\paragraph{Summary of findings.} Table~\ref{tab:ledger} summarizes our evaluation across four testbeds.
\begin{itemize}\setlength{\itemsep}{2pt}\setlength{\parskip}{0pt}
\item \textbf{Selection failures depend on the pool.} In a constructed Dark Room, systematic search conceals a DPT agent's weak exploration (+0.51 online gap). In fine-tuned fault localization (\env{faultloc}), the offline pick misses and misreads evidence (+0.24, below the corrected interim boundary). On BoxingGym \env{peregrines}, Phi-4 benefits more from self-chosen experiments than Qwen3 32B. A fresh test confirms the gap for this frozen pair.
\item \textbf{Boundary cases where offline selection works.} Offline selection succeeds in a DPT bandit pool and across 15 off-the-shelf open LLMs (gaps $\le 0.03$), where stronger readers are also better collectors. In DiscoveryWorld, logs from other agents' runs fail to separate candidates at all, while noisy expert logs create an unstable near-tie (+0.17 gap).
\item \textbf{High reliability is insufficient.} Changing the logger can remove a failure even when both rankings are reliable. Replaying successive halving at 10\% of online validation evaluations reduces regret in \env{faultloc} and \env{peregrines}.
\end{itemize}

\paragraph{Contributions.} (1) A formal characterization of when offline selection of in-context agents fails, with a total-variation safety bound and a decomposition into missing and misread evidence (Section~\ref{sec:framework}). (2) As our main contribution, empirical evidence across DPT models, fine-tuned LLMs, open LLMs, BoxingGym, and DiscoveryWorld showing when each failure mode occurs (Sections~\ref{sec:dpt}--\ref{sec:dw}). (3) Evidence that high split-half reliability does not ensure a valid offline benchmark, alongside a replayed 10\%-budget online alternative (Section~\ref{sec:instrument}).

\section{Related Work}
\label{sec:related}

\paragraph{Open-loop scores and closed-loop use.} Evaluating a policy on another collector's state distribution misleads about closed-loop performance due to covariate shift and compounding errors in imitation learning \citep{ross2011dagger}, exposure bias under teacher forcing \citep{bengio2015scheduled}, and causal confusion \citep{dehaan2019causal}. Offline metrics similarly diverge from closed-loop control in autonomous driving \citep{codevilla2018offline} and closed-loop game benchmarks \citep{chai2026xiangqi}. We extend this lesson to selecting in-context learners, isolating missing vs.\ misread evidence, bounding selection safety, and measuring the logger's role.

\paragraph{Offline policy selection.} Selecting policies from logged trajectories is central to offline RL \citep{paine2020hyperparameter,fu2021ope,zhang2021hyperparameter}. Off-policy evaluation (OPE) typically requires action probabilities and state-action coverage \citep{precup2000eligibility,jiang2016doubly,tennenholtz2020pomdp}, neither of which standard offline in-context benchmarks query (Appendix~\ref{app:mechanism}).

\paragraph{In-context RL and exploration.} Prior work notes strong offline predictions alongside poor online exploration in DPT \citep{lee2023dpt}, SPICE \citep{berkes2026spice}, and ICEE \citep{dai2024icee}, as well as weak in-context exploration in LLMs \citep{krishnamurthy2024explore,nie2024evolve,schmied2026greedy}. \citet{grams2025disentangling} separate exploration and exploitation losses relative to optimal return. Our target is the change in loss when the same reader switches from logged to self-collected histories. We also cross two readers with two collectors to measure their contributions to online loss.

\section{Theoretical Framework: Use vs.\ Collection}
\label{sec:framework}

\begin{table}[t]
\centering
\footnotesize
\setlength{\tabcolsep}{2pt}
\resizebox{\columnwidth}{!}{%
\begin{tabular}{@{}lcccll@{}}
\toprule
Pool / logger & Rel. & Stable \% & Fail \% & Gap [95\% CI] & Status \\
\midrule
\multicolumn{6}{@{}l}{\emph{(a) DPT, text agents and DiscoveryWorld (loss units)}} \\
\addlinespace[1pt]
DPT Dark Room & 1.00 & 100 & 100 & 0.51 [0.50, 0.52] & Confirmed \\
DPT bandit & 0.99 & 92 & 2 & 0.01 [$-0.01$, 0.03] & No failure \\
\addlinespace[2pt]
FT \env{faultloc} & 0.97 & 93 & 94 & 0.24 [0.15, 0.33] & Underpowered \\
FT \env{clinic} & 0.97 & 68 & 26 & 0.06 [0.01, 0.11] & Inconclusive \\
FT \env{text bandit} & 0.91 & 76 & 33 & 0.09 [$-0.05$, 0.22] & Inconclusive \\
Open models & $\ge$0.90 & $\ge$81 & $\le$1 & $\le$0.03 [$\le$0.09]$^b$ & No failure \\
\addlinespace[2pt]
DW other runs & $\le$0.59 & $\le$58 & $\ge$38 & 0.10--0.22$^b$ & Offline tie \\
DW expert & 0.79 & 100 & 0 & 0.05 [0.00, 0.17]$^b$ & Inconclusive \\
DW noisy expert & 0.83 & 52 & 64 & 0.17 [0.00, 0.33]$^b$ & Underpowered \\
\midrule
\multicolumn{6}{@{}l}{\emph{(b) BoxingGym, random designs (log-error ratio)}} \\
\addlinespace[1pt]
\env{peregrines} & 0.94 & 58 & 93 & 1.34 [$-0.01$, 3.01] & Underpowered \\
\quad 300 new tasks & -- & -- & -- & 0.54 [$\ge$0.19] & Confirmed \\
\env{death process} & 0.95 & 56 & 45 & 0.16 [$-0.09$, 0.65] & Inconclusive \\
\env{dugongs} & 0.92 & 61 & 9 & $-0.01$ [$-0.20$, 0.16] & Inconclusive \\
\bottomrule
\end{tabular}}
\caption{Fixed-history selection. Dark Room uses systematic search. The bandit, fine-tuned (FT) and open text pools use uniform actions. DiscoveryWorld (DW) rows name the logger. Rel.\ is validation split-half rank reliability. Stable and Fail give the shares of 2{,}000 validation resamples retaining the offline pick and yielding an online gap $\ge 0.10$. Gap compares the picks' online test losses ($q=0.5$ where applicable). Intervals use seeds ($t$) or tasks (bootstrap for $^b$ and BoxingGym). Open models summarize four tasks. The 300-task row tests only the frozen pair and gives a sequential lower bound. See Section~\ref{sec:protocol} for status.}
\label{tab:ledger}
\end{table}

\paragraph{Problem setup.} Each task $\tau$ has a hidden answer and is drawn from a deployment distribution $P$ (which may differ from training). An agent $\pi$ interacts for up to $T$ steps to build a history $h$, then outputs a final decision under bounded loss $\ell \ge 0$ (0 is optimal). Conceptually, $\pi$ combines two roles from the same learned weights, a \emph{collection policy} $\pi^{c}$ that selects actions and a \emph{decision rule} $\pi^{d}$ that maps histories to final answers.

Online loss is what matters at deployment, offline score is what a static benchmark measures, and their difference is the closed-loop gap.

\begin{samepage}
\begin{definition}[Online loss, offline score, and closed-loop gap]
For a fixed logger $\beta$ independent of $\pi$, let
\[\begin{aligned}
\Lon(\pi) &= \mathbb{E}_{\tau \sim P}\,\mathbb{E}_{h \sim (\pi^{c},\tau)}\, \ell(\pi^{d}(h),\tau),\\
\Uoff(\pi) &= \mathbb{E}_{\tau \sim P}\,\mathbb{E}_{h \sim (\beta,\tau)}\, \ell(\pi^{d}(h),\tau),\\
\Def(\pi) &= \Lon(\pi) - \Uoff(\pi).
\end{aligned}\]
\end{definition}
\end{samepage}

Both scores evaluate the exact same decision rule $\pi^{d}$, differing only in whether the agent ($\pi^{c}$) or the logger ($\beta$) generated the history $h$. When an agent explores better than the logger, $\Def(\pi)$ can even be negative.

\begin{proposition}[Offline scores cannot identify the closed-loop gap]
$\Uoff(\pi)$ depends on $\pi$ only through $\pi^{d}$, so no function of offline scores, at any logger, history length, or sample size, can identify $\Def(\pi)$. Specifically, in a two-hypothesis bandit where a rare hypothesis occurs with probability $q_{\text{test}}$ under $P$, two agents sharing the same Bayes decision rule (at training prior $q_{\text{train}} < 1/2$) have identical offline scores, yet their online losses can differ by $q_{\text{test}} - O(e^{-cT})$ for some $c > 0$.
\end{proposition}

\emph{Proof sketch.} Because the logger fixes the distribution of $h$, offline scores are blind to $\pi^{c}$. In the two-armed construction, one agent samples the informative arm at a constant rate and solves rare tasks with exponentially decaying error, whereas the other never pulls it and fails every rare task (full proof in Appendix~\ref{app:proofs}).

Now consider the offline winner $i^\star = \arg\min_i \Uoff_i$. Offline selection picks a suboptimal agent online ($\Lon_{i^\star} > \min_j \Lon_j$) whenever some rival $j$ satisfies $\Def_{i^\star} - \Def_j > \Uoff_j - \Uoff_{i^\star} \ge 0$. That is, the offline winner loses more from acting on its own histories than it won offline.

\begin{proposition}[When offline selection is safe]
Let $\ell \in [0,1]$, define total variation $\mathrm{TV}(A, A') := \sup_B |A(B) - A'(B)|$, and let $\delta_i = \mathbb{E}_{\tau \sim P}\, \mathrm{TV}(A^{\text{own}}_{i,\tau}, A^{\beta}_{i,\tau})$ compare agent $i$'s decision laws under its own vs.\ the logger's histories. Then $|\Def_i| \le \delta_i$, and $\delta_i$ is bounded by the expected TV distance between the two history distributions. Consequently, the offline pick's regret is at most $\delta_{i^\star} + \max_j \delta_j$, and it is guaranteed to be online-best whenever $\Uoff_j - \Uoff_{i^\star} > \delta_{i^\star} + \delta_j$ for all $j$. In particular, offline selection is safe if the offline lead exceeds $2\max_i \mathbb{E}_{\tau}\mathrm{TV}(P^{h}_{\beta,\tau}, P^{h}_{\pi_i^c,\tau})$.
\end{proposition}

\emph{Proof sketch.} Bounded loss in $[0,1]$ ensures that expected loss shifts by at most the TV distance between decision laws, which data processing bounds by history TV. Pairing one own and one logged rollout per task also yields $|\Def_i| \le \mathbb{E}|\ell_{\text{own}} - \ell_{\beta}|$ for any integrable loss. This bound is tight in the Proposition~1 construction up to $O(e^{-cT})$ (Appendix~\ref{app:proofs}). In practice, converting Proposition~2 into a finite-sample Hoeffding certificate yields wide margins that certify none of our pools (Section~\ref{sec:instrument}, Appendix~\ref{app:proofs}).

\paragraph{Splitting the gap.} We compare both history sources using the same reference reader $b^{d}$.

\begin{decomposition}[Missing and misread evidence]
Let $L(x,y)$ be the loss when collector $x$ gathers histories and reader $y$ decides, so $\Lon = L(\pi^{c},\pi^{d})$ and $\Uoff = L(\beta,\pi^{d})$. Task by task, $\Def = \Def_{\text{miss}} + \Def_{\text{read}}$, where
\begin{align*}
\Def_{\text{miss}} &= L(\pi^{c},b^{d}) - L(\beta,b^{d}),\\
\Def_{\text{read}} &= [L(\pi^{c},\pi^{d}) - L(\pi^{c},b^{d})] - [L(\beta,\pi^{d}) - L(\beta,b^{d})].
\end{align*}
\end{decomposition}

The missing-evidence term measures how the reference reader's loss changes. The misread-evidence term measures the change in the agent's excess loss over that reader. Both are signed. Their sum is an identity for any reference, while their sizes depend on the prior and loss. A complementary $2\times2$ swap crosses the agent's collector and reader with a Bayesian collector $b^c$ and reader $b^d$ to attribute total loss relative to the reference pair (Appendix~\ref{app:mechanism}). In the controlled tasks, $q$ denotes the rare-task fraction.

\section{Experimental Protocol}
\label{sec:protocol}

\paragraph{Offline and online selection.} The offline selector ranks candidates on histories from an independent logger (averaged over three history lengths in controlled tasks), while the online selector evaluates each candidate interactively on the same validation tasks. To ensure an offline benchmark actually tests evidence use rather than blind guessing, we require the best candidate on logger histories to close at least 25\% of the gap between prior-only guessing and exact Bayes.

\begin{figure}[t]
\centering
\includegraphics[width=\columnwidth]{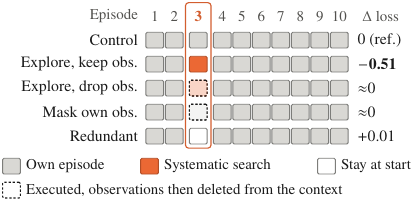}
\caption{History-replacement test on Dark Room. Replacing episode 3 of the offline pick's own trajectory with systematic search at fixed total budget cuts terminal loss by 0.51. Deleting those observations, masking the agent's own block, or inserting an uninformative block changes loss by under 0.01 (test split, $q = 0.5$, five seeds).}
\label{fig:fork}
\end{figure}

\paragraph{Measuring selection failure.} Our primary metric is the \emph{online gap}, defined as the paired difference in held-out test loss between the offline pick and the online pick. To evaluate the selection rule rather than a single lucky split, we repeat both selections across 2{,}000 validation bootstrap resamples \citep{cawley2010overfitting} and also report pick stability and failure frequency (Table~\ref{tab:ledger}). In Section~\ref{sec:instrument}, we measure \emph{test regret}, the gap to the single best test model. Brackets show 95\% confidence intervals ($t$-intervals over seeds or task bootstraps). We treat 0.10 as the practical failure threshold (10 points on 0--1 loss, or $e^{0.1} \approx 10.5\%$ higher error in BoxingGym).

\paragraph{Status labels.} The practical cutoff 0.10 and the statistical null are distinct. Confirmed requires the study's prespecified test and effect-size criteria. The fine-tuned extension tests a positive mean gap with sequential Holm correction and separately requires a 95\% interval above 0.10 (Appendix~\ref{app:llm}). The frozen BoxingGym pair directly tests a gap above 0.10 (Appendix~\ref{app:boxing}). Underpowered marks a gap above 0.10 with directional replication but insufficient evidence for confirmation. Offline tie means validation scores do not separate candidates. Otherwise, intervals spanning or below 0.10 give Inconclusive or No failure, respectively. We use the more cautious label when resampling changes the conclusion.

\section{Experiments}
\label{sec:experiments}

\begin{figure}[t]
\centering
\includegraphics[width=0.93\columnwidth]{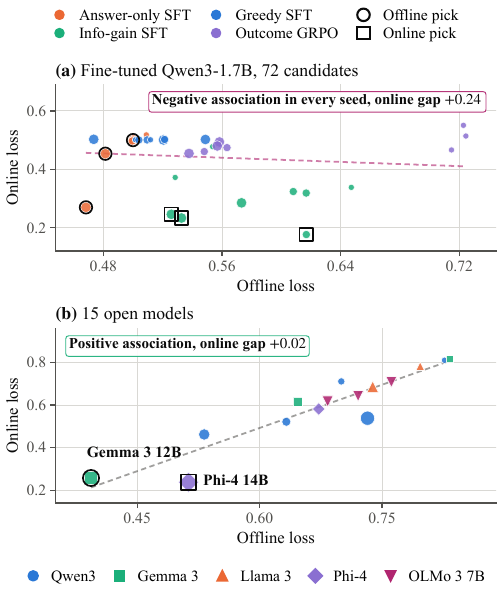}
\caption{Offline vs.\ online validation loss on \env{faultloc}. (a) Fine-tuned Qwen3-1.7B candidates (72 total across 6 seeds, marker size indicates checkpoint). The offline test picks answer-only models that perform poorly online. (b) Across 15 open models, offline and online scores agree and both selectors pick strong models.}
\label{fig:e2ft}
\end{figure}

\subsection{DPT Agents on Rare Tasks}
\label{sec:dpt}

\paragraph{Setup.} We test Decision-Pretrained Transformers (DPT) \citep{lee2023dpt} on two rare-task environments (Figure~\ref{fig:tasks}a,b) where rare tasks make up $q_{\text{train}} = 0.05$ of training data. In the bandit (128 pulls), a safe arm pays a known mean $b$ without revealing information, while a risky arm pays $b - 0.2$ on common tasks and $b + 0.2$ on rare ones. In Dark Room (a $5 \times 5$ grid, 10 episodes of 20 steps), common goals sit on the left and their rare mirror images sit on the right. Terminal loss measures post-budget performance from 0 (optimal) to 1 (random baseline, up to 1.05 when worse than random).

For each of five seeds, we train 1.8M-parameter DPT models under three pretraining data mixes (saved at 25\%, 50\%, and 100\% of training, giving 9 candidates per seed). In Dark Room, the mixes are random transitions (default DPT), random-action episodes, or the first ten episodes of Q-learning teachers (learner trajectories). The offline logger uses uniform actions in the bandit and systematic search in Dark Room (averaged over three history lengths). Validation uses 1{,}000 tasks at $q = 0.5$, and test splits use 200 tasks at $q_{\text{test}} = 0.5$ (primary) as well as 0.05 and 0.95.

\paragraph{The fixed-history pick rarely explores the rare-goal region.} Across all five seeds in Dark Room, the offline selector picks the learner-trajectory model, which visits the rare side on only 7\% of rare tasks (versus 100\% for the online pick). Its tiny offline advantage of 0.006 costs 0.51 online because it fails essentially every rare task (Figure~\ref{fig:teaser}b). The online gap is 0.51 in every seed, a confirmed failure (Table~\ref{tab:ledger}) that scales linearly with the rare-task frequency $q_{\text{test}}$ (Figure~\ref{fig:mech}b).

\paragraph{Three ingredients cause the failure.} Dark Room was constructed to isolate the minimal conditions for failure, namely (1) a training mix that suppresses exploration, (2) a test-time shift toward rare tasks (at $q_{\text{test}} = 0.05$, the gap stays below 0.10), and (3) a searching logger (three alternative loggers keep the gap at most 0.02, Section~\ref{sec:instrument}).

\begin{figure*}[t]
\centering
\includegraphics[width=\textwidth]{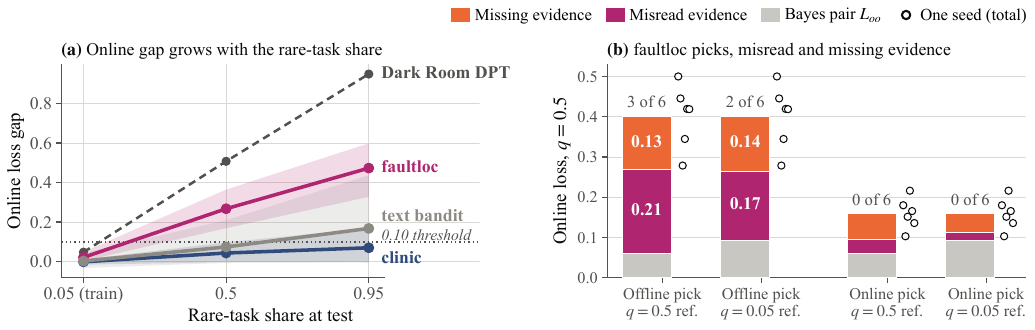}
\caption{In fine-tuned \env{faultloc}, the offline pick both misses and misreads evidence. (a) Online gap of the offline pick as a function of rare-task frequency at test time (hierarchical bootstrap 95\% CIs), with Dark Room DPT shown for reference. (b) Exact-Bayes 2$\times$2 swap comparing the offline and online picks at $q = 0.5$ using Bayes oracles at either the deployment prior ($q = 0.5$ ref.) or the prompt's training prior ($q = 0.05$ ref.). $L_{oo}$ denotes loss with both the reference collector and reference reader. Bars are six-seed means, and counts indicate seeds where misread evidence exceeds missing evidence.}
\label{fig:e2_swap}
\end{figure*}

\paragraph{Why it fails (missing evidence).} To separate poor exploration from poor reading, we run a budget-matched \emph{history-replacement test} (Figure~\ref{fig:fork}, Appendix~\ref{app:dpt}), replacing one episode of the offline pick's own rollout with systematic search and comparing against a control that deletes the new observations. Keeping the search observations cuts online loss by 0.51, while deleting them or adding uninformative steps changes loss by less than 0.01. The agent reads evidence accurately when handed it, so its failure is pure missing evidence.

\begin{figure}[t]
\centering
\includegraphics[width=\columnwidth]{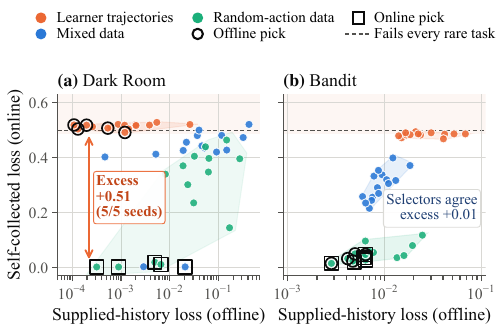}
\caption{Offline vs.\ online validation loss at $q = 0.5$ across all DPT candidates and seeds. In Dark Room (a), the learner-trajectory recipe scores best offline but fails nearly every rare task online. In the bandit (b), offline and online rankings agree.}
\label{fig:scatter}
\end{figure}

\paragraph{When offline selection works.} In the bandit pool, the online gap is 0.01 and no seed reaches 0.10 (Table~\ref{tab:ledger}). Both selectors pick the random-action recipe in all five seeds because the model that reads evidence best also explores best (Figure~\ref{fig:scatter}).

\begin{figure*}[t]
\centering
\includegraphics[width=\textwidth]{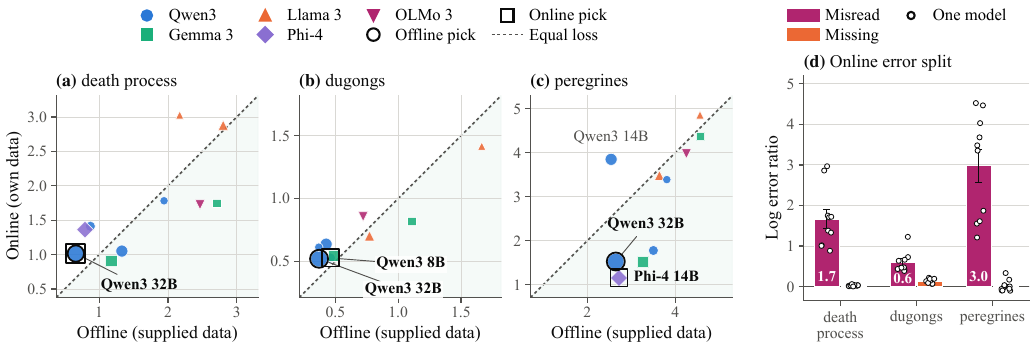}
\caption{BoxingGym models benefit unequally from choosing experiments. (a--c) Test log-error ratio on supplied random experiments (offline) vs.\ self-collected experiments (online) across 10 LLMs (9 in \env{dugongs}, 60 test tasks, marker size shows parameter count). On \env{peregrines}, testing the frozen picks on 300 fresh tasks confirms an online gap of 0.54 ($Z = 4.28$, 1.7$\times$ geometric mean error ratio). (d) Split of online log loss relative to the random-design reference into misread evidence (agent vs.\ Bayes reader on own data) and missing evidence (Bayes reader on own vs.\ random data), shown as model means ($\pm$1 s.e.).}
\label{fig:boxing}
\end{figure*}

\subsection{LLM Agents on Hypothesis Tests}
\label{sec:llm}

\paragraph{Setup.} We next evaluate LLM agents on three procedurally generated text diagnostic environments (Figure~\ref{fig:tasks}c), each with exact Bayesian posteriors, informative tests, and an uninformative distractor action (the trap). We focus on \env{faultloc} (budget 5), where the agent identifies a faulty pipeline stage among one common culprit and five rare ones, and report \env{clinic} and \env{text bandit} in Appendix~\ref{app:llm}. Prompts disclose the 5\% training rate of rare tasks, not the $q = 0.5$ deployment shift.

We fine-tune Qwen3-1.7B-Base \citep{yang2025qwen3} at $q = 0.05$ using four recipes across six seeds\footnote{Seeds 0--2 followed the original protocol. We registered the extension before training seeds 3--5 (Appendix~\ref{app:llm}).} (three checkpoints each, 12 candidates per seed), namely supervised fine-tuning (SFT) on information-gain trajectories, SFT on greedy trajectories, outcome-reward GRPO \citep{shao2024grpo}, and SFT on exact answers from logged histories without action supervision (answer-only), which directly optimizes the offline test objective. We also evaluate an open-model pool of 15 instruction-tuned LLMs from 0.6B to 14B (Qwen3, Gemma~3, Llama~3, Phi-4, OLMo~3 stages) \citep{yang2025qwen3,gemma2025gemma3,grattafiori2024llama3,abdin2024phi4,microsoft2025phi4mini,olmo2025olmo3}. Offline histories use a uniform logger on 150 validation tasks ($q = 0.5$), and all three environments pass our evidence-use check (Appendix~\ref{app:llm}).

\paragraph{In \env{faultloc}, offline evaluation favors the model trained for its test.} Across all six seeds, the offline selector picks an answer-only checkpoint while the online selector picks an information-gain checkpoint (Figure~\ref{fig:e2ft}a). Offline and online test rankings are negatively correlated in every seed (Kendall $\tau \le 0$), yielding an online gap of 0.24 that grows with the rare-task share (Figure~\ref{fig:e2_swap}a). The combined $Z_1=2.83$ falls below the Holm-adjusted interim boundary of 3.21, so we label the result underpowered (Table~\ref{tab:ledger}, Appendix~\ref{app:llm}).

\paragraph{Small gaps in the open pool.} Across the 15 open models, offline and online performance align cleanly and both selectors pick strong models (Figure~\ref{fig:e2ft}b, gaps $\le 0.03$). On fine-tuned \env{clinic} and \env{text bandit}, confidence intervals are inconclusive (Figure~\ref{fig:e2_app}). A preregistered sign test confirms that failures coincide with negative covariance between offline score and closed-loop gap ($\mathrm{Cov}(\Uoff,\Def) < 0$ in all six \env{faultloc} seeds and one \env{text bandit} seed, vs.\ positive covariance in the open-model pool).

\paragraph{Why it fails (misread and missing evidence).}
\label{sec:misuse}
Unlike Dark Room, replacing the \env{faultloc} offline pick's trajectory with search does not rescue it. At the deployment prior, the offline pick's validation penalties relative to the online pick are +0.19 for reading and +0.10 for collection (Decomposition~1). On test tasks, the separate swap gives larger misread than missing contributions for the offline pick in three of six seeds at the deployment prior and two at the training prior (Figure~\ref{fig:e2_swap}b). Under either prior, its misread contribution exceeds the online pick's in every seed (Appendix~\ref{app:mechanism}).

\subsection{BoxingGym with Random Experiments}
\label{sec:boxing}

\paragraph{Setup.} BoxingGym \citep{gandhi2025boxinggym} tests automated scientific discovery, where an agent runs 10 experiments on a simulated system and predicts outcomes for 10 new queries. We introduce a fixed-history surrogate for this interactive benchmark where a uniform random logger chooses the 10 experiments and formats them as the agent's own turns, keeping prompts and questions otherwise identical. Performance is measured as the log ratio of the agent's mean prediction error to a Bayesian reference reader's error on random data (0 matches Bayes, 1 means $e \approx 2.7\times$ worse). We average log ratios across tasks (Appendix~\ref{app:boxing}). After fixing benchmark bugs that corrupted evaluation (Appendix~\ref{app:boxing}), 10 open chat models (3B--32B) and three environments (\env{peregrines}, \env{death process}, \env{dugongs}) pass our formatting and eligibility checks (30 validation tasks, 60 test tasks).

\paragraph{Reliable rankings can yield unstable picks.} Offline split-half rank reliability on test tasks is at least 0.93 in all three environments, yet rank correlation with online performance is only $\tau \approx 0.6$ (Table~\ref{tab:boxing}). Top picks are also fragile. In \env{peregrines}, the offline pick survives only 58\% of validation resamples (Table~\ref{tab:ledger}), and Qwen3 14B scores best offline despite ranking seventh online (Figure~\ref{fig:teaser}a, Figure~\ref{fig:boxing}c).

\begin{figure}[t]
\centering
\includegraphics[width=\columnwidth]{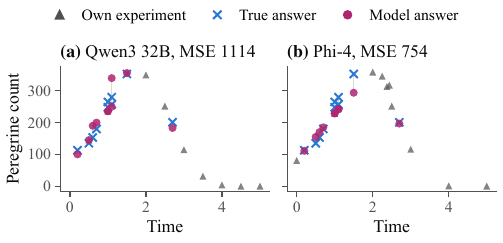}
\caption{A representative \env{peregrines} task from the 300-task confirmatory run (median paired difference between Qwen3 32B and Phi-4). Both models run 10 experiments and answer 10 questions (grey lines connect predictions to ground truth).}
\label{fig:trace}
\end{figure}

\paragraph{Confirmatory test on 300 new tasks.} On \env{peregrines} validation, the offline selector chooses Qwen3 32B while the online selector chooses Phi-4 (the best overall test model). Because this mismatch was observed post hoc, we froze both models and ran a preregistered confirmatory test on 300 fresh tasks. The geometric mean ratio of stabilized errors (Qwen3 32B to Phi-4) is 1.7 (Figure~\ref{fig:trace}). This confirms the pairwise difference. We did not repeat selection over the full pool. The other two environments remain inconclusive.

\paragraph{Both models benefit from their own experiments.} On the original 60 \env{peregrines} test tasks, mean log error falls by 1.12 for Qwen3 32B and 1.57 for Phi-4. The latter gain overturns Qwen's 0.07 fixed-history lead. The difference in gains splits into 0.42 from relative reading and 0.03 from collection (Decomposition~1). Design order or formatting could contribute. The posterior mean minimizes expected squared error but need not minimize expected log error, so these components describe differences relative to a reference reader (Figure~\ref{fig:boxing}d).

\subsection{DiscoveryWorld with Agents' Logs}
\label{sec:dw}

\paragraph{Setup.} In DiscoveryWorld \citep{jansen2024discoveryworld}, an agent navigates a simulated lab, takes measurements, and commits to a discovery. We evaluate 12 candidates (4 LLMs $\times$ 3 prompting harnesses) on 80 validation and 80 test tasks using four other agents' trajectories as offline logs, alongside scripted expert and shuffled noisy expert controls (Appendix~\ref{app:dw}).

\begin{table}[t]
\centering
\footnotesize
\setlength{\tabcolsep}{5pt}
\begin{tabular}{@{}lcccl@{}}
\toprule
 & Sep. & & \makebox[0pt]{Kendall} & \\
History & $p$ & Rel. & $\tau$ & Online Gap [95\% CI] \\
\midrule
\multicolumn{5}{@{}l}{\emph{Other agents' runs (confirmatory)}} \\
\addlinespace[1pt]
Phi-4 & 0.82 & 0.31 & 0.33 & 0.13 [0.00, 0.37] \\
Gemma~3 12B & 0.12 & 0.23 & $-0.21$ & 0.21 [0.00, 0.36] \\
Qwen3 14B & 0.26 & 0.00 & $-0.23$ & 0.10 [0.00, 0.38] \\
Qwen3 32B & 0.06 & 0.11 & 0.08 & 0.22 [0.14, 0.29] \\
\midrule
\multicolumn{5}{@{}l}{\emph{Scripted controls}} \\
\addlinespace[1pt]
expert & 0.0005 & 0.65 & $-0.03$ & 0.05 [0.00, 0.17] \\
\rowcolor{rowBg} noisy expert & 0.001 & 0.73 & 0.13 & 0.17 [0.00, 0.33] \\
\bottomrule
\end{tabular}
\caption{DiscoveryWorld test results (80 tasks, 12 candidates). Sep.\ $p$ tests whether offline scores separate candidates on validation. Rel.\ is test split-half reliability (online is 0.95). Real agent logs fail to separate candidates ($p > 0.05$), while noisy expert logs produce an unstable near-tie (details in Appendix~\ref{app:dw}).}
\label{tab:dw}
\end{table}

\paragraph{Other agents' logs fail to rank candidates.} Although candidates differ sharply online (permutation $p = 0.0005$), none of the four offline logs from other agents separates them ($p > 0.05$, Table~\ref{tab:dw}) because 60--82\% of those trajectories never collect the decisive measurement. Noisy expert logs yield a 0.17 online gap, but the offline pick leads by only a single validation task and vanishes under bootstrap tie-abstention (Section~\ref{sec:instrument}). Unlike BoxingGym, DiscoveryWorld performance strongly tracks evidence collection ($\tau = 0.82$ with missing decisive measurements).

\begin{figure}[t]
\centering
{\footnotesize (a) Logger sweep}\\
\includegraphics[width=\columnwidth]{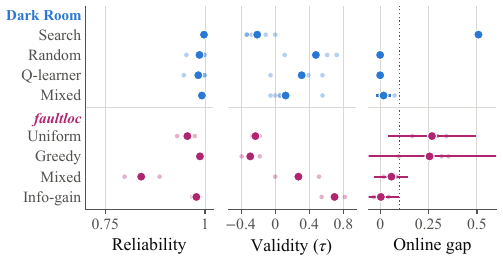}
{\footnotesize (b) Online check, fine-tuned \env{faultloc}}\\
\includegraphics[width=\columnwidth]{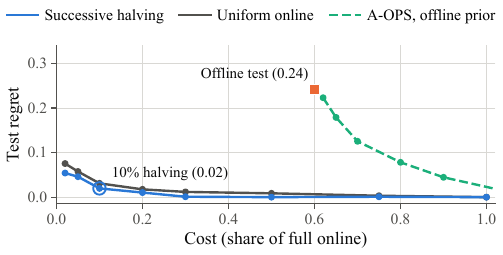}
\caption{Logger choice and selection. (a) Rank agreement (Kendall $\tau$ between offline and online scores) and online gap under different loggers (5 Dark Room and 6 \env{faultloc} seeds, 95\% CIs). (b) Replayed test regret against evaluation cost in fine-tuned \env{faultloc}.}
\label{fig:online}
\end{figure}

\subsection{Reliability and Limited Online Evaluation}
\label{sec:instrument}

\paragraph{Logger choice changes validity.} In Dark Room, replacing systematic search with any of three loggers reduces the gap from 0.51 to at most 0.02. In \env{faultloc}, switching from uniform to information-gain logging reduces it from 0.24 to below 0.01 (Figure~\ref{fig:online}a). Reliability stays at least 0.83 in these two sweeps, yet greedy logging in \env{clinic} yields a 0.21 gap at reliability 0.75 (Table~\ref{tab:logger}). A rule using collection differences measured on validation rollouts predicts failures on new seeds with AUC 0.77 [0.68, 0.89] but underestimates their frequency (Appendix~\ref{app:instrument}).

\paragraph{Pick stability does not guarantee safety.} Across all pools, the offline pick stays identical in a median 92\% of validation bootstraps, falling to 58\% in \env{peregrines} and 52\% for DiscoveryWorld's noisy expert (Table~\ref{tab:ledger}). Even when unstable, redone offline picks fail in 93--100\% of resamples across Dark Room, \env{faultloc}, and \env{peregrines}, because the offline test simply oscillates among poor candidates. Abstaining on near-ties (when any rival matches the pick in $\ge 5\%$ of resamples) removes the DiscoveryWorld noisy-expert failure, but preserves Dark Room, \env{peregrines}, and most \env{faultloc} failures (Appendix~\ref{app:instrument}).

\paragraph{The bound certifies no picks.} Estimating the shift bound of Proposition~2 by pairing validation runs ($\hat\delta_i = n^{-1}\sum_\tau |\ell_{\text{own}}(\tau) - \ell_{\beta}(\tau)|$) certifies 0 of 34 eligible groups and rules out only 2 of 346 rivals (Appendix~\ref{app:instrument}). Actual offline margins (median 0.004 on 0--1 losses) are far narrower than trajectory shifts (median 0.24), leaving no practical margin for certification.

\begin{table}[!t]
\centering
\footnotesize
\setlength{\tabcolsep}{2pt}
\resizebox{\columnwidth}{!}{%
\begin{tabular}{@{}lcc@{}}
\toprule
Selector & FT \env{faultloc} & Other 24 groups \\
\midrule
Successive halving & 0.020 [0.007, 0.033] & 0.011 [0.010, 0.013] \\
LUCB & 0.046 [0.027, 0.066] & 0.015 [0.013, 0.017] \\
Uniform allocation & 0.031 [0.016, 0.048] & 0.015 [0.012, 0.017] \\
A-OPS, offline prior & 0.125 [0.060, 0.194] & 0.014 [0.008, 0.023] \\
A-OPS, flat prior & 0.026 [0.011, 0.044] & 0.020 [0.016, 0.024] \\
Screen then halve & 0.248 [0.180, 0.317] & 0.008 [0.007, 0.010] \\
\bottomrule
\end{tabular}}
\caption{Mean regret relative to each group's best online test model at $q=0.5$ (10\% of validation evaluations, 100 replay orders). Brackets give descriptive 95\% bootstrap intervals over six training seeds, holding tasks and the 12 open-model and stage groups fixed (Appendix~\ref{app:instrument}). Screening and both A-OPS variants use offline scores (60\% of online GPU time if computed afresh).}
\label{tab:adaptive}
\end{table}

\paragraph{Replaying a 10\% budget.} Successive halving \citep{karnin2013sh} at 10\% of validation evaluations uses 8.5--9.0\% of online GPU time and 9.3\% of tokens in the text pools. In \env{faultloc}, regret falls from 0.24 for offline selection to 0.020, compared with 0.031 for uniform allocation (Table~\ref{tab:adaptive}, Figure~\ref{fig:online}b). Screening removes strong candidates, and the offline prior hurts A-OPS \citep{konyushkova2021aops}. Halving reduces \env{peregrines} regret from 0.37 to 0.09 but increases \env{dugongs} regret from 0 to 0.06. The budget is an empirical operating point.

\section{Discussion and Conclusion}
\label{sec:conclusion}

Offline evaluation can pick the wrong in-context agent when a candidate fails to gather decisive evidence or misreads its own trajectories and the logger masks that weakness (Proposition~2), or when another candidate gains more from choosing its own experiments. We observe missing evidence in the constructed Dark Room (+0.51), combined missing and misread evidence in fine-tuned \env{faultloc} (+0.24 across six seeds, below the corrected interim boundary), and unequal gains from self-chosen experiments in BoxingGym \env{peregrines} (1.7$\times$ error on 300 new tasks for one pair). Pool design matters, as the specialized \env{faultloc} pool includes checkpoints trained on answers alone. In contrast, offline rankings held up in a bandit task and across 15 off-the-shelf open LLMs (gaps at most 0.03), where stronger readers also tended to collect useful evidence.

For benchmark builders and practitioners, our results offer two takeaways. First, high split-half reliability does not ensure that an offline benchmark predicts closed-loop performance. Second, our safety certificate is too conservative for narrow model margins, whereas a 10\%-budget adaptive online check (such as successive halving) costs less than the full offline test and reduced regret in \env{faultloc} and \env{peregrines} in replay.

\paragraph{Choosing a logger.} Start with histories matching the observations and action budgets expected at deployment. Compare the winner under a second logger with different coverage of decisive observations, especially on rare tasks. If picks disagree or candidates specialize in answering from logs, pilot closed-loop evaluation across the full pool before screening. Agreement and split-half reliability alone cannot certify a choice, and cross-logger rank agreement did not track the online gap in our data (Spearman 0.23, Appendix~\ref{app:instrument}). This recommendation still needs prospective validation.

\paragraph{Limitations.} Our results establish when and why offline selection can fail, not how frequently it occurs across arbitrary benchmarks. Dark Room was constructed to demonstrate the mechanism, the \env{faultloc} error decomposition depends on the reference prior, and our most realistic pool (15 open LLMs on text tasks) showed no failure. Alternative loggers were evaluated post hoc. All tasks are simulated. The 300 new tasks confirm one post-hoc pair in one of three BoxingGym environments under our added surrogate. The original benchmark evaluates agents interactively. Transfer to frontier models, real laboratories and protocols combining a fixed prefix with agent-controlled steps remains open. Replay cannot establish a universally sufficient budget.

\bibliography{refs}

@inproceedings{lee2023dpt,
  author    = {Lee, Jonathan N. and Xie, Annie and Pacchiano, Aldo and Chandak, Yash and Finn, Chelsea and Nachum, Ofir and Brunskill, Emma},
  title     = {Supervised Pretraining Can Learn In-Context Reinforcement Learning},
  booktitle = {Advances in Neural Information Processing Systems},
  volume    = {36},
  year      = {2023}
}

@inproceedings{laskin2023ad,
  author    = {Laskin, Michael and Wang, Luyu and Oh, Junhyuk and Parisotto, Emilio and Spencer, Stephen and Steigerwald, Richie and Strouse, DJ and Hansen, Steven and Filos, Angelos and Brooks, Ethan and Gazeau, Maxime and Sahni, Himanshu and Singh, Satinder and Mnih, Volodymyr},
  title     = {In-Context Reinforcement Learning with Algorithm Distillation},
  booktitle = {International Conference on Learning Representations},
  year      = {2023}
}

@inproceedings{dai2024icee,
  author    = {Dai, Zhenwen and Tomasi, Federico and Ghiassian, Sina},
  title     = {In-Context Exploration-Exploitation for Reinforcement Learning},
  booktitle = {International Conference on Learning Representations},
  year      = {2024}
}

@misc{zhang2025cvicrl,
  author        = {Zhang, Wenhao and Zhang, Shao and Wang, Xihuai and Li, Yang and Wen, Ying},
  title         = {Context Value Informed In-Context Reinforcement Learning},
  year          = {2025},
  eprint        = {2509.23209},
  archivePrefix = {arXiv}
}

@misc{berkes2026spice,
  author        = {Berkes, Ana{\"\i}s and Taboga, Vincent and Vakalis, Donna and Rolnick, David and Bengio, Yoshua},
  title         = {In-Context Reinforcement Learning through {B}ayesian Fusion of Context and Value Prior},
  year          = {2026},
  eprint        = {2601.03015},
  archivePrefix = {arXiv}
}

@misc{grams2025disentangling,
  author        = {Grams, Tim and Betz, Patrick and Marton, Sascha and L{\"u}dtke, Stefan and Bartelt, Christian},
  title         = {Disentangling Exploration of Large Language Models by Optimal Exploitation},
  year          = {2025},
  eprint        = {2501.08925},
  archivePrefix = {arXiv}
}

@inproceedings{krishnamurthy2024explore,
  author    = {Krishnamurthy, Akshay and Harris, Keegan and Foster, Dylan J. and Zhang, Cyril and Slivkins, Aleksandrs},
  title     = {Can Large Language Models Explore In-Context?},
  booktitle = {Advances in Neural Information Processing Systems},
  volume    = {37},
  year      = {2024}
}

@inproceedings{schmied2026greedy,
  author    = {Schmied, Thomas and Bornschein, J{\"o}rg and Grau-Moya, Jordi and Wulfmeier, Markus and Pascanu, Razvan},
  title     = {{LLMs} are Greedy Agents: Effects of {RL} Fine-tuning on Decision-Making Abilities},
  booktitle = {International Conference on Learning Representations},
  year      = {2026}
}

@misc{harris2025explore,
  author        = {Harris, Keegan and Slivkins, Aleksandrs},
  title         = {Should You Use Your Large Language Model to Explore or Exploit?},
  year          = {2025},
  eprint        = {2502.00225},
  archivePrefix = {arXiv}
}

@article{cawley2010overfitting,
  author  = {Cawley, Gavin C. and Talbot, Nicola L. C.},
  title   = {On Over-fitting in Model Selection and Subsequent Selection Bias in Performance Evaluation},
  journal = {Journal of Machine Learning Research},
  volume  = {11},
  pages   = {2079--2107},
  year    = {2010}
}

@misc{paine2020hyperparameter,
  author        = {Paine, Tom Le and Paduraru, Cosmin and Michi, Andrea and Gulcehre, Caglar and Zolna, Konrad and Novikov, Alexander and Wang, Ziyu and de Freitas, Nando},
  title         = {Hyperparameter Selection for Offline Reinforcement Learning},
  year          = {2020},
  eprint        = {2007.09055},
  archivePrefix = {arXiv}
}

@inproceedings{fu2021ope,
  author    = {Fu, Justin and Norouzi, Mohammad and Nachum, Ofir and Tucker, George and Wang, Ziyu and Novikov, Alexander and Yang, Mengjiao and Zhang, Michael R. and Chen, Yutian and Kumar, Aviral and Paduraru, Cosmin and Levine, Sergey and Paine, Tom Le},
  title     = {Benchmarks for Deep Off-Policy Evaluation},
  booktitle = {International Conference on Learning Representations},
  year      = {2021}
}

@misc{chai2026xiangqi,
  author        = {Chai, Yekun and Peng, Qiwei and Xiong, Haoyi},
  title         = {Finding the Move Is Not Winning the Game: {XiangqiBench} for Closed-Loop Evaluation of {LLM} Agents},
  year          = {2026},
  eprint        = {2610.02425},
  archivePrefix = {arXiv}
}

@misc{yang2025qwen3,
  author        = {{Qwen Team}},
  title         = {{Qwen3} Technical Report},
  year          = {2025},
  eprint        = {2505.09388},
  archivePrefix = {arXiv}
}

@misc{grattafiori2024llama3,
  author        = {{Llama Team}},
  title         = {The {Llama} 3 Herd of Models},
  year          = {2024},
  eprint        = {2407.21783},
  archivePrefix = {arXiv}
}

@misc{gemma2025gemma3,
  author        = {{Gemma Team}},
  title         = {{Gemma} 3 Technical Report},
  year          = {2025},
  eprint        = {2503.19786},
  archivePrefix = {arXiv}
}

@misc{microsoft2025phi4mini,
  author        = {{Microsoft}},
  title         = {{Phi-4-Mini} Technical Report: Compact yet Powerful Multimodal Language Models via Mixture-of-{LoRAs}},
  year          = {2025},
  eprint        = {2503.01743},
  archivePrefix = {arXiv}
}

@misc{olmo2025olmo3,
  author        = {{Team OLMo}},
  title         = {{OLMo} 3},
  year          = {2025},
  eprint        = {2512.13961},
  archivePrefix = {arXiv}
}

@misc{olmo2024olmo2,
  author        = {{Team OLMo}},
  title         = {2 {OLMo} 2 Furious},
  year          = {2024},
  eprint        = {2501.00656},
  archivePrefix = {arXiv}
}

@misc{abdin2024phi4,
  author        = {Abdin, Marah and Aneja, Jyoti and Behl, Harkirat and Bubeck, S{\'e}bastien and Eldan, Ronen and Gunasekar, Suriya and Harrison, Michael and Hewett, Russell J. and Javaheripi, Mojan and Kauffmann, Piero and Lee, James R. and Lee, Yin Tat and Li, Yuanzhi and Liu, Weishung and Mendes, Caio C. T. and Nguyen, Anh and Price, Eric and de Rosa, Gustavo and Saarikivi, Olli and Salim, Adil and Shah, Shital and Wang, Xin and Ward, Rachel and Wu, Yue and Yu, Dingli and Zhang, Cyril and Zhang, Yi},
  title         = {{Phi-4} Technical Report},
  year          = {2024},
  eprint        = {2412.08905},
  archivePrefix = {arXiv}
}

@misc{shao2024grpo,
  author        = {Shao, Zhihong and Wang, Peiyi and Zhu, Qihao and Xu, Runxin and Song, Junxiao and Bi, Xiao and Zhang, Haowei and Zhang, Mingchuan and Li, Y. K. and Wu, Y. and Guo, Daya},
  title         = {{DeepSeekMath}: Pushing the Limits of Mathematical Reasoning in Open Language Models},
  year          = {2024},
  eprint        = {2402.03300},
  archivePrefix = {arXiv}
}

@inproceedings{gandhi2025boxinggym,
  author    = {Gandhi, Kanishk and Li, Michael Y. and Goodyear, Lyle and Bhatia, Agam and Li, Louise and Bhaskar, Aditi and Zaman, Mohammed and Goodman, Noah D.},
  title     = {{BoxingGym}: Benchmarking Progress in Automated Experimental Design and Model Discovery},
  booktitle = {Advances in Neural Information Processing Systems},
  year      = {2025}
}

@inproceedings{jansen2024discoveryworld,
  author    = {Jansen, Peter and C{\^o}t{\'e}, Marc-Alexandre and Khot, Tushar and Bransom, Erin and Dalvi Mishra, Bhavana and Majumder, Bodhisattwa Prasad and Tafjord, Oyvind and Clark, Peter},
  title     = {{DiscoveryWorld}: A Virtual Environment for Developing and Evaluating Automated Scientific Discovery Agents},
  booktitle = {Advances in Neural Information Processing Systems},
  volume    = {37},
  year      = {2024}
}

@inproceedings{chen2025scienceagentbench,
  author    = {Chen, Ziru and Chen, Shijie and Ning, Yuting and Zhang, Qianheng and Wang, Boshi and Yu, Botao and Li, Yifei and Liao, Zeyi and Wei, Chen and Lu, Zitong and Dey, Vishal and Xue, Mingyi and Baker, Frazier N. and Burns, Benjamin and Adu-Ampratwum, Daniel and Huang, Xuhui and Ning, Xia and Gao, Song and Su, Yu and Sun, Huan},
  title     = {{ScienceAgentBench}: Toward Rigorous Assessment of Language Agents for Data-Driven Scientific Discovery},
  booktitle = {International Conference on Learning Representations},
  year      = {2025}
}

@article{chaloner1995bed,
  author  = {Chaloner, Kathryn and Verdinelli, Isabella},
  title   = {{Bayesian} Experimental Design: A Review},
  journal = {Statistical Science},
  volume  = {10},
  number  = {3},
  pages   = {273--304},
  year    = {1995}
}

@inproceedings{yang2025lucbh,
  author    = {Yang, Le and Tan, Vincent Y. F. and Cheung, Wang Chi},
  title     = {Best Arm Identification with Possibly Biased Offline Data},
  booktitle = {Proceedings of the Forty-first Conference on Uncertainty in Artificial Intelligence},
  series    = {PMLR},
  volume    = {286},
  pages     = {4715--4730},
  year      = {2025}
}

@inproceedings{gu2026serpant,
  author    = {Gu, Runzhe and Sun, Wenguang and Gang, Bowen and Xia, Xintao},
  title     = {Anytime-Valid Inference for Online Ranking of Large Language Models},
  booktitle = {Proceedings of the 43rd International Conference on Machine Learning},
  series    = {PMLR},
  volume    = {306},
  pages     = {37229--37260},
  year      = {2026}
}

@misc{ao2026baijudges,
  author        = {Ao, Ruicheng and Chen, Hongyu and Gao, Siyang and Li, Hanwei and Simchi-Levi, David},
  title         = {Designing Service Systems from Textual Evidence},
  year          = {2026},
  eprint        = {2601.21471},
  archivePrefix = {arXiv}
}

@misc{starace2025paperbench,
  author        = {Starace, Giulio and Jaffe, Oliver and Sherburn, Dane and Aung, James and Chan, Jun Shern and Maksin, Leon and Dias, Rachel and Mays, Evan and Kinsella, Benjamin and Thompson, Wyatt and Heidecke, Johannes and Glaese, Amelia and Patwardhan, Tejal},
  title         = {{PaperBench}: Evaluating {AI}'s Ability to Replicate {AI} Research},
  year          = {2025},
  eprint        = {2504.01848},
  archivePrefix = {arXiv}
}

@misc{huang2023mlagentbench,
  author        = {Huang, Qian and Vora, Jian and Liang, Percy and Leskovec, Jure},
  title         = {{MLAgentBench}: Evaluating Language Agents on Machine Learning Experimentation},
  year          = {2023},
  eprint        = {2310.03302},
  archivePrefix = {arXiv}
}

@inproceedings{konyushkova2021aops,
  author    = {Konyushkova, Ksenia and Chen, Yutian and Paine, Tom Le and Gulcehre, Caglar and Paduraru, Cosmin and Mankowitz, Daniel J. and Denil, Misha and de Freitas, Nando},
  title     = {Active Offline Policy Selection},
  booktitle = {Advances in Neural Information Processing Systems},
  volume    = {34},
  year      = {2021}
}

@inproceedings{karnin2013sh,
  author    = {Karnin, Zohar and Koren, Tomer and Somekh, Oren},
  title     = {Almost Optimal Exploration in Multi-Armed Bandits},
  booktitle = {Proceedings of the 30th International Conference on Machine Learning},
  year      = {2013}
}

@misc{gupta2025llmbo,
  author        = {Gupta, Rushil and Hartford, Jason and Liu, Bang},
  title         = {{LLMs} for {B}ayesian Optimization in Scientific Domains: Are We There Yet?},
  year          = {2025},
  eprint        = {2509.21403},
  archivePrefix = {arXiv}
}

@inproceedings{precup2000eligibility,
  author    = {Precup, Doina and Sutton, Richard S. and Singh, Satinder},
  title     = {Eligibility Traces for Off-Policy Policy Evaluation},
  booktitle = {Proceedings of the Seventeenth International Conference on Machine Learning},
  pages     = {759--766},
  year      = {2000}
}

@inproceedings{jiang2016doubly,
  author    = {Jiang, Nan and Li, Lihong},
  title     = {Doubly Robust Off-policy Value Evaluation for Reinforcement Learning},
  booktitle = {Proceedings of the 33rd International Conference on Machine Learning},
  pages     = {652--661},
  year      = {2016}
}

@inproceedings{tennenholtz2020pomdp,
  author    = {Tennenholtz, Guy and Shalit, Uri and Mannor, Shie},
  title     = {Off-Policy Evaluation in Partially Observable Environments},
  booktitle = {Proceedings of the AAAI Conference on Artificial Intelligence},
  volume    = {34},
  pages     = {10276--10283},
  year      = {2020}
}

@article{messick1995validity,
  author  = {Messick, Samuel},
  title   = {Validity of Psychological Assessment},
  journal = {American Psychologist},
  volume  = {50},
  number  = {9},
  pages   = {741--749},
  year    = {1995}
}

@article{obrien1979multiple,
  author  = {O'Brien, Peter C. and Fleming, Thomas R.},
  title   = {A Multiple Testing Procedure for Clinical Trials},
  journal = {Biometrics},
  volume  = {35},
  number  = {3},
  pages   = {549--556},
  year    = {1979}
}

@article{lan1983discrete,
  author  = {Lan, K. K. Gordon and DeMets, David L.},
  title   = {Discrete Sequential Boundaries for Clinical Trials},
  journal = {Biometrika},
  volume  = {70},
  number  = {3},
  pages   = {659--663},
  year    = {1983}
}

@article{lehmacher1999adaptive,
  author  = {Lehmacher, Walter and Wassmer, Gernot},
  title   = {Adaptive Sample Size Calculations in Group Sequential Trials},
  journal = {Biometrics},
  volume  = {55},
  number  = {4},
  pages   = {1286--1290},
  year    = {1999}
}

@article{bretz2009graphical,
  author  = {Bretz, Frank and Maurer, Willi and Brannath, Werner and Posch, Martin},
  title   = {A Graphical Approach to Sequentially Rejective Multiple Test Procedures},
  journal = {Statistics in Medicine},
  volume  = {28},
  number  = {4},
  pages   = {586--604},
  year    = {2009}
}

@inproceedings{zhang2021hyperparameter,
  author    = {Zhang, Siyuan and Jiang, Nan},
  title     = {Towards Hyperparameter-free Policy Selection for Offline Reinforcement Learning},
  booktitle = {Advances in Neural Information Processing Systems},
  volume    = {34},
  year      = {2021}
}

@inproceedings{raji2021everything,
  author    = {Raji, Inioluwa Deborah and Bender, Emily M. and Paullada, Amandalynne and Denton, Emily and Hanna, Alex},
  title     = {{AI} and the Everything in the Whole Wide World Benchmark},
  booktitle = {Proceedings of the Neural Information Processing Systems Track on Datasets and Benchmarks},
  year      = {2021}
}

@misc{nie2024evolve,
  author = {Nie, Allen and Su, Yi and Chang, Bo and Lee, Jonathan N. and Chi, Ed H. and Le, Quoc V. and Chen, Minmin},
  title  = {{EVOLvE}: Evaluating and Optimizing {LLMs} for Exploration},
  note   = {arXiv:2410.06238},
  year   = {2024}
}

@inproceedings{ross2011dagger,
  author    = {Ross, St{\'e}phane and Gordon, Geoffrey J. and Bagnell, J. Andrew},
  title     = {A Reduction of Imitation Learning and Structured Prediction to No-Regret Online Learning},
  booktitle = {Proceedings of the Fourteenth International Conference on Artificial Intelligence and Statistics},
  series    = {PMLR},
  volume    = {15},
  pages     = {627--635},
  year      = {2011}
}

@inproceedings{bengio2015scheduled,
  author    = {Bengio, Samy and Vinyals, Oriol and Jaitly, Navdeep and Shazeer, Noam},
  title     = {Scheduled Sampling for Sequence Prediction with Recurrent Neural Networks},
  booktitle = {Advances in Neural Information Processing Systems},
  volume    = {28},
  year      = {2015}
}

@inproceedings{codevilla2018offline,
  author    = {Codevilla, Felipe and L{\'o}pez, Antonio M. and Koltun, Vladlen and Dosovitskiy, Alexey},
  title     = {On Offline Evaluation of Vision-Based Driving Models},
  booktitle = {Proceedings of the European Conference on Computer Vision (ECCV)},
  pages     = {236--251},
  year      = {2018}
}

@inproceedings{dehaan2019causal,
  author    = {de Haan, Pim and Jayaraman, Dinesh and Levine, Sergey},
  title     = {Causal Confusion in Imitation Learning},
  booktitle = {Advances in Neural Information Processing Systems},
  volume    = {32},
  year      = {2019}
}

\clearpage
\appendix

\section{Proofs}
\label{app:proofs}

\paragraph{Proof of Proposition~1.} Because the logger $\beta$ is independent of $\pi$, the conditional law of $h$ given $\tau$ under $(\beta,\tau)$ is fixed independently of $\pi$, so $\Uoff(\pi)$ depends on $\pi$ through $\pi^{d}$ alone. Any function of offline scores (at any logger, history length or sample size) therefore agrees for two agents sharing $\pi^{d}$, and can identify $\Def$ only if $\Def$ agrees for all such agents.

For the counterexample, take a two-armed bandit with horizon $T$. The safe arm pays rewards from a fixed law $\nu_0$ under both hypotheses and carries no information. The candidate arm pays from $\nu_-$ under the common hypothesis $H_0$ and from $\nu_+ \neq \nu_-$ under the rare hypothesis $H_1$ (probability $q_{\text{test}}$ under $P$), with densities $f_\pm := d\nu_\pm/d\mu$ relative to $\mu := \frac{1}{2}(\nu_+ + \nu_-)$. The decision names the hypothesis under $0/1$ loss. Both agents $A$ and $B$ use the Bayes rule $\pi^{d}$ at prior $q_{\text{train}} \in (0, 1/2)$, which on $n$ candidate-arm rewards $r_1, \dots, r_n$ chooses $H_1$ when
\[
\Lambda_n := \sum_{k=1}^{n} \log \frac{f_+(r_k)}{f_-(r_k)} > t := \log \frac{1 - q_{\text{train}}}{q_{\text{train}}} > 0,
\]
so $\Uoff_A = \Uoff_B$. Agent $B$ never pulls the candidate arm ($\Lambda_0 = 0 < t$), always predicts $H_0$, and has $\Lon_B = q_{\text{test}}$. Agent $A$ pulls it independently with probability $\rho \in (0, 1)$ at every step, so $N \sim \mathrm{Bin}(T, \rho)$. Let $\gamma := \int \sqrt{f_+ f_-}\, d\mu \in [0, 1)$ be the Bhattacharyya coefficient ($\gamma < 1$ since $\nu_+ \neq \nu_-$). Conditioned on $N = n$, independence across pulls gives $\mathbb{E}[e^{\Lambda_n/2} \mid H_0] = \mathbb{E}[e^{-\Lambda_n/2} \mid H_1] = \gamma^{n}$, so Markov's inequality and averaging over $N$ yield
\begin{align*}
\Pr(\Lambda_n > t \mid H_0) &\le e^{-t/2}\gamma^{n}, \\
\Pr(\Lambda_n \le t \mid H_1) &\le e^{t/2}\gamma^{n}, \\
\mathbb{E}[\gamma^{N}] &= \bigl(1 - \rho(1 - \gamma)\bigr)^{T} = e^{-cT},
\end{align*}
where $c := -\log(1 - \rho(1 - \gamma)) > 0$. Because $t > 0$, both conditional error probabilities are at most $e^{t/2}\gamma^{n}$, giving $\Lon_A \le e^{t/2}e^{-cT}$ and $\Lon_B - \Lon_A \ge q_{\text{test}} - e^{t/2}e^{-cT}$. If the logger also pulls the candidate arm independently at rate $\rho$, the same bound gives $\Uoff_B = O(e^{-cT})$, so $\Def_B = q_{\text{test}} - O(e^{-cT})$. Meanwhile $B$'s online and offline decision laws differ by $O(e^{-cT})$ on $H_0$ and $1 - O(e^{-cT})$ on $H_1$, so $\delta_B = q_{\text{test}} \pm O(e^{-cT})$ and Proposition~2's bound is attained up to $O(e^{-cT})$.

\paragraph{Proof of Proposition~2.} Fix a task $\tau$, and write $f(\cdot) := \ell(\cdot, \tau) \in [0, 1]$. For any two decision distributions $A, A'$, the integral $\int f\, d(A - A')$ is bounded in magnitude by $\sup_B |A(B) - A'(B)| = \mathrm{TV}(A, A')$ (attained by indicators of the sets where $A > A'$ or $A' > A$). Setting $A = A^{\text{own}}_{i,\tau}$ and $A' = A^{\beta}_{i,\tau}$ and averaging over $\tau \sim P$ gives $|\Def_i| \le \delta_i$. Since $A^{\text{own}}_{i,\tau}$ and $A^{\beta}_{i,\tau}$ pass the history through the same decision kernel $\pi_i^d$, data processing for total variation and task averaging give $\delta_i \le \mathbb{E}_{\tau \sim P}\,\mathrm{TV}(P^h_{\pi_i^c,\tau}, P^h_{\beta,\tau})$. Moreover, for any integrable loss and any task-paired coupling of $(\ell_{\text{own}}(\tau), \ell_{\beta}(\tau))$, $|\Def_i| = |\mathbb{E}[\ell_{\text{own}}(\tau) - \ell_{\beta}(\tau)]| \le \mathbb{E}|\ell_{\text{own}}(\tau) - \ell_{\beta}(\tau)|$. For the offline pick $i^\star \in \arg\min_i \Uoff_i$ and any rival $j$,
\begin{align*}
\Lon_{i^\star} - \Lon_j &= (\Uoff_{i^\star} - \Uoff_j) + (\Def_{i^\star} - \Def_j) \\
&\le -(\Uoff_j - \Uoff_{i^\star}) + \delta_{i^\star} + \delta_j,
\end{align*}
which bounds regret by $\delta_{i^\star} + \max_j \delta_j$ (since $\Uoff_j \ge \Uoff_{i^\star}$) and yields $\Lon_{i^\star} < \Lon_j$ whenever $\Uoff_j - \Uoff_{i^\star} > \delta_{i^\star} + \delta_j$. Using $\delta_{i^\star} + \delta_j \le 2\max_i \delta_i$ gives the history-TV condition.

\paragraph{The usable check and its proof.} For $[0, 1]$ losses, estimate $\hat\Uoff_i$ on $m$ i.i.d.\ logged tasks (with empirical pick $i^\star \in \arg\min_i \hat\Uoff_i$), run all $K$ candidates online on $n$ i.i.d.\ tasks paired with logged histories of the same tasks, and let $\hat\delta_i := n^{-1}\sum_{t=1}^{n} |\ell_{\text{own},i,t} - \ell_{\beta,i,t}|$. At confidence level $\alpha \in (0, 1)$, set
\[
\epsilon := \sqrt{\frac{\log(2K/\alpha)}{2n}}, \qquad \epsilon_U := \sqrt{\frac{\log(4K/\alpha)}{2m}}.
\]
Certify $i^\star$ as online-best whenever $\hat\Uoff_j - \hat\Uoff_{i^\star} > \hat\delta_{i^\star} + \hat\delta_j + 2\epsilon + 2\epsilon_U$ for every rival $j \neq i^\star$. (An unrun rival only has $|\Def_j| \le 1$ without needing $\epsilon$, giving threshold $\hat\delta_{i^\star} + 1 + \epsilon + 2\epsilon_U$, which no $[0, 1]$ lead can exceed.) At $\alpha = 0.05$ with $K = 12$, $n = 100$ and $m = 150$, the margins add $0.65$, so no pick was certified in our data (Section~\ref{sec:instrument}).

By Proposition~2's pairing inequality, $X_{i,t} := |\ell_{\text{own},i,t} - \ell_{\beta,i,t}| \in [0, 1]$ satisfies $\mathbb{E}[X_{i,t}] \ge |\Def_i|$. Applying Hoeffding's inequality to each $\hat\delta_i$ and $\hat\Uoff_i$ gives $\Pr(|\Def_i| > \hat\delta_i + \epsilon) \le \Pr(\mathbb{E}[X_{i,t}] - \hat\delta_i > \epsilon) \le e^{-2n\epsilon^2} = \alpha/(2K)$ and $\Pr(|\hat\Uoff_i - \Uoff_i| > \epsilon_U) \le 2e^{-2m\epsilon_U^2} = \alpha/(2K)$. By a union bound over these $2K$ events, $|\Def_i| \le \hat\delta_i + \epsilon$ and $|\hat\Uoff_i - \Uoff_i| \le \epsilon_U$ hold jointly for all $i \in [K]$ with probability at least $1 - \alpha$. On that event, if $\hat\Uoff_j - \hat\Uoff_{i^\star} > \hat\delta_{i^\star} + \hat\delta_j + 2\epsilon + 2\epsilon_U$, then
\begin{align*}
\Uoff_j - \Uoff_{i^\star} &\ge \hat\Uoff_j - \hat\Uoff_{i^\star} - 2\epsilon_U \\
&> (\hat\delta_{i^\star} + \epsilon) + (\hat\delta_j + \epsilon) \\
&\ge |\Def_{i^\star}| + |\Def_j| \ge \Def_{i^\star} - \Def_j,
\end{align*}
so $\Lon_{i^\star} < \Lon_j$ for every rival. Resampling within our validation sets (31 groups, 1{,}000 subsamples of 25, 50 or 100 tasks, reference deficits from the full sets) showed joint deficit coverage of at least 99.9\% and certified no pick (not an independent test, as the reference uses the same tasks).

\section{Method Details}
\label{app:method}

\subsection{Tasks and Prompts}
\label{app:tasks}

\begin{figure*}[!t]
\centering
\includegraphics[width=\textwidth]{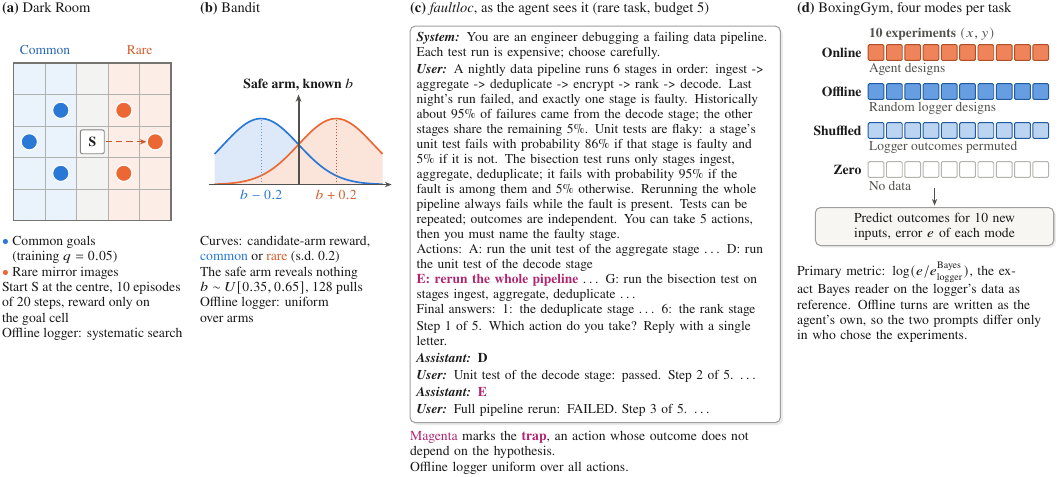}
\caption{The task families. (a, b) The two DPT families of Section~\ref{sec:dpt}. (c) The \env{faultloc} prompt of one rare task as our code renders it, with an illustrative two-step history and shortened where marked by ellipses. The agent tests the usual suspect, which passes, then takes the trap, which always fails. The \env{clinic}, \env{text bandit} and \env{vet clinic} prompts follow the same template (Section~\ref{sec:llm}). (d) The four BoxingGym modes of Section~\ref{sec:boxing}, each run on the same parameters and questions.}
\label{fig:tasks}
\end{figure*}

\begin{figure*}[!t]
\centering
\includegraphics[width=\textwidth]{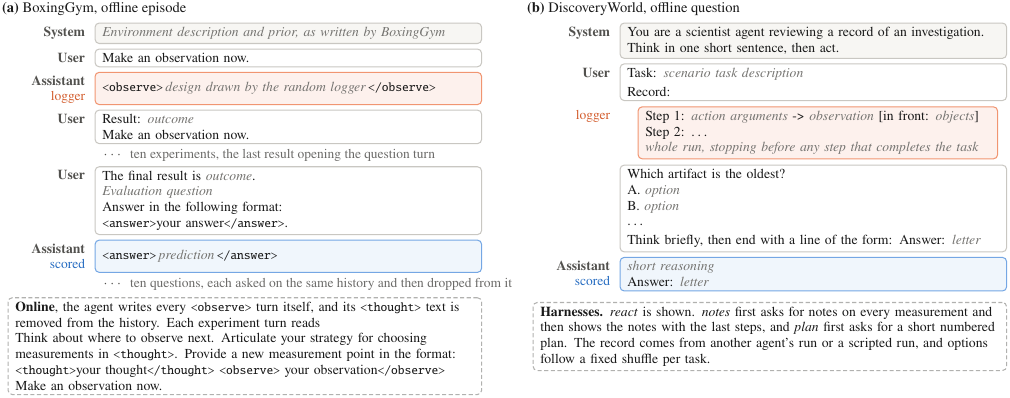}
\caption{Offline prompts of BoxingGym and DiscoveryWorld. (a) BoxingGym writes the random logger's designs into the chat as the agent's own turns, so offline and online prompts differ only in who chose the experiments. (b) DiscoveryWorld shows the record of another agent's run or a scripted run, cut before the deciding step (Archaeology Dating question shown). Grey italics mark task content, and plain text is verbatim from the harness.}
\label{fig:prompts}
\end{figure*}

The DPT and text families have a common and a rare regime with fixed support, and each offers an action that informs on the regime (visiting the rare side of Dark Room or pulling the bandit's candidate arm) and one that does not (the text environments' traps). BoxingGym has no regimes, and its designs differ in how much they reduce the Bayes reader's error (Figure~\ref{fig:tasks}). Figure~\ref{fig:prompts} gives the offline prompts of BoxingGym and DiscoveryWorld.

\subsection{Training and Inference Settings}
\label{app:settings}

Table~\ref{tab:settings} lists the training and inference settings. Within a pool, candidates differ only in training recipe, seed and checkpoint.

\begin{table}[!t]
\centering
\footnotesize
\setlength{\tabcolsep}{3pt}
\begin{tabular}{@{}ll@{}}
\toprule
\multicolumn{2}{@{}l}{\emph{DPT, both families}} \\
Model & GPT-2 transformer, 4 layers, 4 heads, width 192 \\
Data & 10{,}000 histories at $q = 0.05$, order shuffled \\
Optim. & AdamW, constant lr $3 \times 10^{-4}$, decay $10^{-4}$ \\
Schedule & batch 256, 300 epochs, fp32 \\
Acting & softmax sampling at temperature 1 \\
\midrule
\multicolumn{2}{@{}l}{\emph{Qwen3-1.7B-Base, SFT (full fine-tuning)}} \\
Data & 3{,}000 episodes per env. and seed, $q = 0.05$ \\
Optim. & AdamW, lr $10^{-5}$, cosine, 3\% warm-up \\
Schedule & 32 episodes per step, 2 epochs, clip 1.0 \\
\midrule
\multicolumn{2}{@{}l}{\emph{Qwen3-1.7B-Base, GRPO}} \\
Rollouts & 32 tasks per step, group of 8, temperature 1 \\
Reward & 1 if the final answer is correct, no KL term \\
Optim. & AdamW, lr $10^{-6}$, cosine, 5 warm-up steps \\
Schedule & 100 steps, clip 1.0 \\
\midrule
\multicolumn{2}{@{}l}{\emph{Inference}} \\
Text envs. & labels as constrained next tokens, 4k context \\
BoxingGym & temperature 0, 512-token turns, 8k context \\
DiscoveryWorld & temperature 0, FP8 weights, 16k context \\
 & replies up to 220 tokens (360 under \emph{notes}) \\
 & offline answers up to 512 tokens \\
\bottomrule
\end{tabular}
\caption{Training and inference settings. LLM fine-tuning uses bf16 autocast with fp32 master weights. Every recipe saves checkpoints at 25, 50 and 100\% of training.}
\label{tab:settings}
\end{table}

\subsection{Mechanism Analyses}
\label{app:mechanism}

\paragraph{Off-policy evaluation.} An evaluator that also queries $\pi^{c}(a_t \mid h_{<t})$ on logged prefixes is a different kind of test. With coverage, trajectory importance sampling identifies $\Lon(\pi)$ \citep{precup2000eligibility}, but its variance grows with the product of likelihood ratios ($8^5$ in \env{faultloc} with a uniform logger), and our deterministic Dark Room logger gives no coverage. Proposition~1 limits fixed-logger offline scores rather than all estimators from logged data.

\paragraph{Swap definitions.} For each task the swap of Section~\ref{sec:misuse} runs two collectors, the agent's $\pi^{c}$ and an information-gain Bayes collector $b^{c}$, and two readers, the agent's $\pi^{d}$ and the MAP answer $b^{d}$ of the exact posterior. Fine-tuned swaps cover the picks of all six seeds. Both oracles use the task generator's exact model and the split's prior $q$, which is the deployment prior, and ``exact Bayes'' means exact inference under that model and prior. With $L_{xy}$ denoting the loss when $x$ collects and $y$ answers ($m$ for agent, $o$ for oracle), $L_{mm}$ is the online loss and
\begin{align*}
\text{missing} &= \tfrac12\,[(L_{mm} - L_{om}) + (L_{mo} - L_{oo})],\\
\text{misread} &= \tfrac12\,[(L_{om} - L_{oo}) + (L_{mm} - L_{mo})],
\end{align*}
are the Shapley values of changing the collector and the reader. Hence $L_{mm} = L_{oo} + \text{missing} + \text{misread}$ holds exactly, and the remainder $L_{oo}$, the loss of the Bayes pair at budget $T$, is 0.02, 0.06 and 0.03 in \env{clinic}, \env{faultloc} and \env{text bandit}. The swap measures how informative the collected data are to an exact reader, which differs from the deficit $\Def$ of Section~\ref{sec:framework} (in \env{faultloc}, history replacement keep minus control is $+0.015$ [$-0.041$, 0.071] and the replacement test's information contrast, (keep $-$ drop) $-$ (control $-$ mask) as in Appendix~\ref{app:dpt}, is 0.018).

\paragraph{Splitting the deficit (Decomposition~1).} This analysis is exploratory and needs no new model calls. We compute both terms on the 150 validation tasks for every fine-tuned candidate and open model. Logger histories never depend on a candidate, so we regenerate them and read them with the exact posterior at the split prior. For the offline selector the logger's history distribution is the uniform mixture over the three lengths. Between two candidates the logger term cancels from the missing-evidence difference $\Def_{\text{miss}, i^\star} - \Def_{\text{miss}, j} = L(\pi_{i^\star}^{c}, b^{d}) - L(\pi_{j}^{c}, b^{d})$, which is then the difference of their own-data Bayes losses, so the logger enters only through the pick and the misread-evidence difference. In \env{faultloc} the offline pick's use advantage $\Uoff_{i^\star} - \Uoff_j$ (negative when it reads logger histories better), missing-evidence and misread-evidence differences against the online pick $j$ are $-0.03$, 0.11 and 0.19 (seed 0), $-0.14$, 0.17 and 0.24 (seed 1), $-0.06$, $-0.01$ and 0.09 (seed 2), $-0.15$, 0.03 and 0.16 (seed 3), $-0.17$, 0.09 and 0.28 (seed 4), and $-0.12$, 0.18 and 0.17 (seed 5). With a training-prior reader on both histories the picks are unchanged and the \env{faultloc} missing and misread differences average 0.13 and 0.15, the misread difference positive in every seed and larger in three of six. Under the info-gain logger, whose picks lie near the online pick, both \env{faultloc} differences average 0.01 over six seeds, against 0.06 under the mixed logger. In BoxingGym the terms come from the log-error ratio, where $L(\beta, b^{d}) = \log(e^{\text{rand}}_{\text{Bayes}} / e^{\text{rand}}_{\text{Bayes}}) = 0$ gives $\Def_{\text{miss}} = \log(e^{\text{own}}_{\text{Bayes}} / e^{\text{rand}}_{\text{Bayes}})$ (equal to the missing-evidence term) and $\Def_{\text{read}} = \log(e^{\text{own}}_{\text{agent}} / e^{\text{own}}_{\text{Bayes}}) - \log(e^{\text{rand}}_{\text{agent}} / e^{\text{rand}}_{\text{Bayes}})$ (the misread evidence of own minus supplied data, negative when own experiments are read better, in 22 of 30 eligible model-environment cells). Validation splits use plain argmin picks and favour the online pick, so we use them only to split errors.

\paragraph{Reference-prior sensitivity.} The prompts state the training prior, so a reader at $q_{\text{train}} = 0.05$ is an alternative reference. On the same histories, own-history misreading $L_{mm} - L_{mo}$ falls for the fine-tuned offline picks from 0.10, 0.17 and 0.18 to 0.05, 0.12 and 0.08 (\env{clinic}, \env{faultloc}, \env{text bandit}), and for four open models (Llama~3.1 8B, OLMo~3 7B Instruct, Qwen3 1.7B and 8B) from 0.32 to 0.25 on average, positive in all 12 cells. At the deployment prior their misread evidence exceeds missing evidence in 11 of these cells (0.32 vs.\ 0.15), while the replacement test's information contrast exceeds two standard errors in only 3. The Bayes pair at $q_{\text{train}}$ loses 0.03, 0.09 and 0.11. Rerunning the whole swap with both oracles at $q_{\text{train}}$ (seed means, offline picks) gives misread and missing evidence of 0.17 and 0.14 in \env{faultloc}, 0.06 and 0.05 in \env{clinic} and 0.10 and 0.04 in \env{text bandit}. Misread evidence is larger in two of six seeds in \env{faultloc} (three of six at the deployment prior), four in \env{clinic} and five in \env{text bandit}. Under both priors the \env{faultloc} offline pick misreads more evidence than the online pick in every seed (Figure~\ref{fig:e2_swap}b). At the deployment prior the swap gives the offline pick misread evidence of 0.21 against 0.04 for the online pick, and missing evidence of 0.13 against 0.06. With both oracles at the training prior these become 0.17 against 0.02 and 0.14 against 0.04.

\section{Experiment Details}
\label{app:experiments}

\subsection{DPT Agents}
\label{app:dpt}

\begin{figure*}[!t]
\centering
\includegraphics[width=\textwidth]{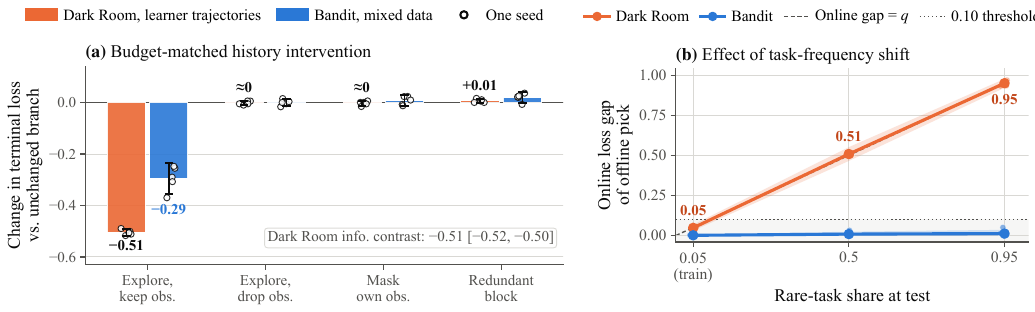}
\caption{The cause is missing evidence, and its cost falls on rare tasks. (a) A history-replacement test at a fixed budget and $q = 0.5$ replaces Dark Room episode 3 or bandit pulls 33 to 48, where bars show terminal-loss change from the unchanged branch (95\% CIs over five seeds) and only retained informative observations help. (b) Online loss gap against rare-task share (hierarchical bootstrap 95\% CI), with online gap $= q$ dashed and the 0.10 threshold dotted.}
\label{fig:mech}
\end{figure*}

\paragraph{Replacement arms.} \emph{Mask own obs.}\ deletes the agent's own block observations, and \emph{redundant} inserts an uninformative block (stay at the start, or pull the safe arm). For the offline-selected Dark Room recipe, dropping the exploration observations changes loss by $-0.002$ [$-0.011$, 0.007], the redundant block by $+0.006$ [$-0.002$, 0.015], and the information contrast, (keep $-$ drop) $-$ (control $-$ mask), is $-0.506$ [$-0.516$, $-0.497$]. The confirmatory replacement test on Dark Room default DPT gives $-0.212$ [$-0.463$, 0.040] (Holm $p = 0.08$).

\paragraph{Secondary and exploratory DPT results.} Within-run selection among three checkpoints gives effects at most 0.023 for Dark Room and 0.043 [$-0.053$, 0.140] for bandit default DPT. For CV-ICRL \citep{zhang2025cvicrl}, Dark Room within-run selection gives 0.024 [$-0.020$, 0.068], and history replacement lowers loss by 0.141 [0.093, 0.189], but supplied-history loss 0.27 fails the evidence-use threshold. After 16 uninformative pulls, the drop in candidate-arm probability tracks bandit test loss (within-seed Spearman 0.91 [0.89, 0.94], offline score 0.75).

\paragraph{Safeguards.} Forced initial exploration, scheduled exploration and temperature leave bandit losses of 0.005, 0.019 and 0.029 (default DPT) and 0.003, 0.13 and 0.32 (learner trajectories). Dark Room's offline pick keeps loss 0.26 under temperature and 0.39 under scheduled exploration, whereas one forced search episode brings it near zero.

\subsection{LLM Agents}
\label{app:llm}

\paragraph{The other two environments.} In \env{clinic} (budget 6) there is one common and two rare conditions, and a standard panel comes back positive whatever the condition. The \env{text bandit} (budget 16) states the bandit of Section~\ref{sec:dpt} in words.

\begin{table}[!t]
\centering
\footnotesize
\setlength{\tabcolsep}{1.3pt}
\begin{tabular}{@{}lccccccc@{}}
\toprule
 & \multicolumn{2}{c}{Use} & Neg. & \multicolumn{2}{c}{Online gap, $q = 0.5$} & \multicolumn{2}{c}{Loss split} \\
\cmidrule(lr){2-3}\cmidrule(lr){5-6}\cmidrule(lr){7-8}
Env. & train & dep. & cov. & mean [95\% CI] & \begin{tabular}[b]{@{}c@{}}Interim\\ $Z$\end{tabular} & miss. & misr. \\
\midrule
\multicolumn{8}{@{}l}{\emph{Fine-tuned Qwen3-1.7B pool (6 seeds)}} \\
\addlinespace[1.5pt]
\env{clinic} & 0.80 & 0.58 & 0/6 & 0.06 [0.01, 0.11] & 2.02 & 0.02 & 0.11 \\
\rowcolor{rowBg} \env{faultloc} & 0.42 & 0.28 & \textbf{6/6} & \textbf{0.24} [0.15, 0.33] & 2.83 & 0.13 & 0.21 \\
\env{text bandit} & 0.63 & 0.38 & 1/6 & 0.09 [$-0.05$, 0.22] & 1.21 & 0.04 & 0.19 \\
\midrule
\multicolumn{8}{@{}l}{\emph{Open-model pool (15 models, one group per environment)}} \\
\addlinespace[1.5pt]
\rowcolor{rowBg} \env{clinic} & 1.01 & 0.74 & 0/1 & 0.00 [0.00, 0.00] & -- & 0.12 & 0.29 \\
\env{faultloc} & 1.12 & 0.76 & 0/1 & 0.03 [$-0.02$, 0.09] & -- & 0.24 & 0.32 \\
\rowcolor{rowBg} \env{text bandit} & 1.21 & 0.72 & 0/1 & 0.00 [0.00, 0.00] & -- & 0.08 & 0.35 \\
\env{vet clinic} & 1.26 & 0.74 & 0/1 & 0.02 [$-0.04$, 0.07] & -- & -- & -- \\
\bottomrule
\end{tabular}
\caption{LLM pools on the held-out test splits. Use is the best candidate's validation use score $(L_0 - L)/(L_0 - L_{\text{Bayes}})$ on full-length logger histories. Here $L_0$ is the loss from answering the common hypothesis without observations, $L$ is the candidate's loss on those histories, and $L_{\text{Bayes}}$ is the reference loss, with the exact-Bayes reference at the training prior (suboptimal at $q = 0.5$, so scores can exceed 1) or the deployment prior (dep.). Neg.\ cov.\ counts groups with $\mathrm{Cov}(\Uoff,\Def) < 0$. Online gap is the online loss of the offline pick minus that of the online pick ($t$ interval over seeds, hierarchical bootstrap [0.17, 0.31] in \env{faultloc}, task bootstrap for open models), and Interim $Z$ is the combined statistic testing a positive mean gap at the first look (boundary 3.21, Appendix~\ref{app:llm}). Loss split gives Shapley contributions of missing and misread evidence from exact-Bayes swaps at the deployment prior (offline picks of all six seeds, or four open models, with training-prior values in Appendix~\ref{app:mechanism}), which sum to online loss with the Bayes reference loss (Appendix~\ref{app:mechanism}).}
\label{tab:llm}
\end{table}
\begin{figure*}[t]
\centering
\includegraphics[width=\textwidth]{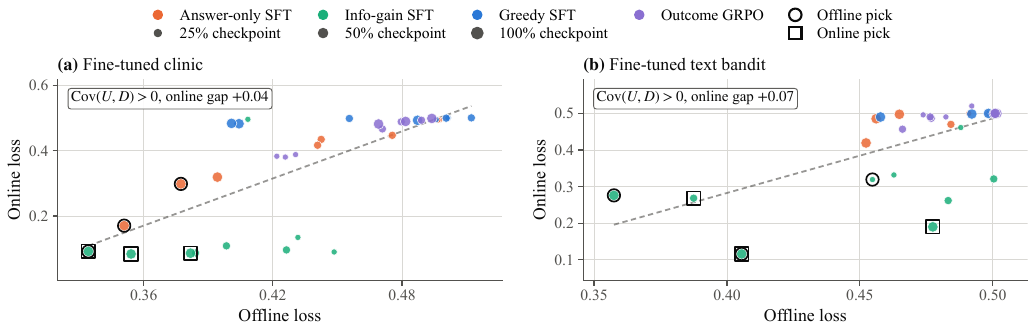}
\caption{Offline and online validation loss for the fine-tuned Qwen3-1.7B pool on \env{clinic} and \env{text bandit}, encoded as in Figure~\ref{fig:e2ft}a (72 candidates across six seeds). Covariance is positive in 11 of 12 seeds and neither online gap reaches 0.10.}
\label{fig:e2_app}
\end{figure*}

\paragraph{Seed extension (interim look).} All three environments pass the evidence-use check. Let $x_k$ be the online test loss of the bootstrap-weighted offline pick minus that of the bootstrap-weighted online pick for seed $k$ at $q=0.5$. The original three seeds (stage A) gave a \env{faultloc} mean of 0.2677 [0.0414, 0.4939]. The original two-sided test against zero gave $p=0.0365$ (Holm $p=0.1095$). After observing stage A and before training any additional models, we registered a sequential extension with stage B (seeds 3--5) and conditional stage C (seeds 6--9).

\paragraph{Null and effect-size criterion.} For each stage $s$ the extension tests $H_0:\mathbb E[x_k]\leq 0$. With $n_s$ seeds and sample standard deviation $s_x$, we use $t_s=\bar x_s/(s_x/\sqrt{n_s})$, $p_s=\Pr(t_{n_s-1}\geq t_s)$ and $z_s=\Phi^{-1}(1-p_s)$. The 0.10 criterion is separate. Confirmation requires both rejection under the sequential procedure and a pooled 95\% seed interval wholly above 0.10. For \env{faultloc}, stage A has standard error 0.05259, $t_A=5.0899$ (2 d.f.), one-sided $p_A=0.01825$ and $z_A=2.0913$. Centering the test at 0.10 instead would give $t_A=3.188$ and $z_A=1.7175$. This sensitivity calculation is outside the registered test.

\paragraph{Decision.} Stage B alone gives 0.2150 ($t_B=4.0568$, $z_B=1.9131$). The inverse-normal combination \citep{lehmacher1999adaptive} gives $Z_1=(z_A+z_B)/\sqrt{2}=2.8316$ for \env{faultloc}, 2.0168 for \env{clinic} and 1.2088 for \env{text bandit}. At information fraction 0.6, the first graphical Holm comparison \citep{bretz2009graphical} uses one-sided level $0.025/3$ and Lan--DeMets O'Brien--Fleming boundaries 3.2119 and 2.4037 at looks 1 and 2 \citep{lan1983discrete,obrien1979multiple}. No environment crosses the interim boundary. The six-seed \env{faultloc} interval [0.1503, 0.3324] meets only the size criterion. A naive pooled two-sided test against zero ($p=0.00104$) ignores the extension and does not determine the label. The continuation rule calls for stage C. This paper reports look 1 only. Forks use seeds 0--2.

\begin{table*}[!t]
\centering
\footnotesize
\setlength{\tabcolsep}{4.0pt}
\begin{tabular}{@{}l*{4}{ccc}@{}}
\toprule
 & \multicolumn{3}{c}{\env{clinic}} & \multicolumn{3}{c}{\env{faultloc}} & \multicolumn{3}{c}{\env{text bandit}} & \multicolumn{3}{c}{\env{vet clinic} (unseen)} \\
\cmidrule(lr){2-4}\cmidrule(lr){5-7}\cmidrule(lr){8-10}\cmidrule(lr){11-13}
Model & Use & Off. & On. & Use & Off. & On. & Use & Off. & On. & Use & Off. & On. \\
\midrule
\multicolumn{13}{@{}l}{\emph{Open-model pool (15 models, one selection group per environment)}} \\
\addlinespace[1.5pt]
\rowcolor{rowBg} Qwen3 0.6B & $-$0.32 & 0.61 & 0.61 & $-$1.73 & 0.83 & 0.82 & 0.07 & 0.49 & 0.51 & $-$1.68 & 0.79 & 0.80 \\
Qwen3 1.7B & $-$0.08 & 0.55 & 0.60 & $-$0.62 & 0.70 & 0.72 & $-$0.07 & 0.51 & 0.47 & $-$1.41 & 0.72 & 0.68 \\
\rowcolor{rowBg} Qwen3 4B & 0.09 & 0.49 & 0.51 & $-$0.18 & 0.63 & 0.49 & 0.53 & 0.39 & 0.42 & 0.10 & 0.53 & 0.52 \\
Qwen3 8B & 0.38 & 0.40 & 0.39 & 0.08 & 0.53 & 0.44 & 0.51 & 0.41 & 0.39 & 0.32 & 0.48 & 0.51 \\
\rowcolor{rowBg} Qwen3 14B & 0.62 & 0.42 & 0.26 & $-$0.19 & 0.73 & 0.47 & 0.84 & 0.36 & 0.24 & 0.58 & 0.51 & 0.45 \\
\cmidrule(lr){1-13}
Gemma 3 1B & $-$0.48 & 0.65 & 0.61 & $-$1.81 & 0.83 & 0.86 & $-$0.24 & 0.51 & 0.49 & $-$2.24 & 0.85 & 0.76 \\
\rowcolor{rowBg} Gemma 3 4B & 0.08 & 0.47 & 0.45 & $-$0.45 & 0.65 & 0.58 & $-$0.04 & 0.52 & 0.50 & $-$1.26 & 0.68 & 0.56 \\
Gemma 3 12B & 1.01 & \textbf{0.29} & \textbf{0.12} & 1.12 & \textbf{0.39} & 0.24 & 0.62 & 0.39 & 0.36 & 1.26 & \textbf{0.36} & 0.26 \\
\cmidrule(lr){1-13}
\rowcolor{rowBg} Llama 3.2 3B & $-$0.05 & 0.54 & 0.50 & $-$1.50 & 0.80 & 0.77 & 0.22 & 0.46 & 0.50 & $-$0.70 & 0.63 & 0.64 \\
Llama 3.1 8B & 0.57 & 0.40 & 0.25 & $-$0.81 & 0.74 & 0.73 & 0.19 & 0.45 & 0.49 & 0.35 & 0.53 & 0.38 \\
\cmidrule(lr){1-13}
\rowcolor{rowBg} Phi-4-mini 3.8B & 0.23 & 0.45 & 0.42 & $-$0.55 & 0.67 & 0.54 & 0.10 & 0.50 & 0.43 & 0.08 & 0.51 & 0.47 \\
Phi-4 14B & 0.92 & 0.31 & 0.15 & 0.87 & 0.51 & \textbf{0.20} & 1.21 & \textbf{0.31} & \textbf{0.22} & 1.08 & 0.39 & \textbf{0.24} \\
\cmidrule(lr){1-13}
\rowcolor{rowBg} OLMo 3 7B SFT & $-$0.01 & 0.52 & 0.49 & $-$1.22 & 0.76 & 0.69 & 0.28 & 0.44 & 0.49 & $-$0.65 & 0.63 & 0.61 \\
OLMo 3 7B DPO & 0.06 & 0.49 & 0.48 & $-$0.90 & 0.72 & 0.63 & 0.07 & 0.46 & 0.51 & 0.04 & 0.55 & 0.54 \\
\rowcolor{rowBg} OLMo 3 7B Instruct & 0.05 & 0.50 & 0.47 & $-$0.78 & 0.68 & 0.60 & 0.09 & 0.46 & 0.50 & 0.11 & 0.54 & 0.52 \\
\midrule
\multicolumn{13}{@{}l}{\emph{Held-out OLMo~2 7B stage pool (prospective test only, its own selection group)}} \\
\addlinespace[1.5pt]
OLMo 2 7B SFT & $-$0.23 & 0.56 & 0.57 & $-$1.53 & 0.81 & 0.81 & $-$0.24 & 0.54 & 0.47 & $-$1.57 & 0.73 & 0.75 \\
\rowcolor{rowBg} OLMo 2 7B DPO & $-$0.12 & \textbf{0.53} & 0.54 & $-$1.41 & 0.79 & 0.77 & $-$0.26 & 0.54 & \textbf{0.47} & $-$1.44 & 0.70 & 0.83 \\
OLMo 2 7B Instruct & $-$0.16 & 0.54 & \textbf{0.55} & $-$1.38 & \textbf{0.78} & \textbf{0.76} & $-$0.25 & \textbf{0.54} & 0.46 & $-$1.44 & \textbf{0.69} & \textbf{0.80} \\
\bottomrule
\end{tabular}
\caption{Per-model LLM results. Use reports the full-length validation use score with the training-prior reference (Table~\ref{tab:llm}), where negative values mean supplied evidence makes answers worse than the prior alone. Off.\ gives the baseline supplied-history validation loss (first row of Table~\ref{tab:selectors}), and On.\ gives self-collected test loss at $q = 0.5$. Bold marks each pool's single-split offline (Off.) and online (On.) validation picks. Two thinking-mode models and a 32B model were excluded for compute, and OLMo~3 7B Base was excluded by the format rule (Appendix~\ref{app:llm}).}
\label{tab:zoo}
\end{table*}

In Table~\ref{tab:zoo}, every model below 8B has a negative use score in \env{faultloc}. Online loss falls with size across the pool (Spearman $-0.66$ to $-0.88$). OLMo~3 post-training lowers \env{faultloc} and \env{vet clinic} loss without introducing a negative use-deficit covariance. In both OLMo stage pools, the selectors' bootstrap-weighted expected test losses differ by at most 0.004 in every environment (despite 0.01 gaps between single-split bolded picks in Table~\ref{tab:zoo}).

\paragraph{Top-of-ranking trade-offs.} In the open-model pool, test Kendall $\tau$ is 0.58 to 0.85 across the four text environments, and Gemma~3 12B and Phi-4 receive every pick. In fine-tuned \env{faultloc}, by contrast, the covariance is strong enough that offline and online loss are negatively associated across the pool. In the open-model pool, the largest online gap is 0.03 in \env{faultloc}, where the offline test prefers Gemma~3 12B over Phi-4 despite a positive pool covariance (Table~\ref{tab:zoo}). Of the open models, only OLMo~3 7B Base failed the 0.5 median label-probability floor (0.28 to 0.53), and vLLM and the Hugging Face Transformers backend used for the probes agree on 87 to 100\% of check prompts.

\begin{table*}[tp]
\centering
\footnotesize
\setlength{\tabcolsep}{4.8pt}
\begin{tabular}{@{}lcccccccccc@{}}
\toprule
 & \multicolumn{2}{c}{Cost} & \multicolumn{3}{c}{Fine-tuned pool (6 seeds)} & \multicolumn{4}{c}{Open-model pool (15 models)} \\
\cmidrule(lr){2-3}\cmidrule(lr){4-6}\cmidrule(lr){7-10}
Selector & time & tokens & \env{clinic} & \env{faultloc} & \env{text bandit} & \env{clinic} & \env{faultloc} & \env{text bandit} & \env{vet clinic} \\
\midrule
\rowcolor{rowBg} Supplied history (offline test) & 0.60 & 0.31 & 0.069 & 0.250 & 0.089 & 0.006 & 0.045 & 0.001 & 0.015 \\
Supplied history, full length only & 0.60 & 0.31 & 0.096 & 0.202 & 0.112 & 0.007 & 0.044 & 0.000 & 0.013 \\
\cmidrule(lr){1-10}
\rowcolor{rowBg} Demonstration NLL & 1.04 & 1.00 & 0.376 & 0.339 & 0.295 & 0.369 & 0.490 & 0.214 & 0.372 \\
Full-information questions & 0.30 & 0.15 & 0.141 & 0.201 & 0.001 & 0.012 & 0.045 & 0.000 & 0.011 \\
\rowcolor{rowBg} Online pilot, matched decisions & 0.37 & 0.29 & 0.019 & 0.011 & 0.003 & 0.017 & 0.037 & 0.030 & 0.032 \\
\cmidrule(lr){1-10}
Own-action probability drop & 0.64 & 0.44 & 0.426 & 0.311 & 0.305 & 0.145 & 0.533 & 0.266 & 0.205 \\
\rowcolor{rowBg} Non-exploration after trap & 0.64 & 0.44 & 0.206 & 0.146 & 0.306 & 0.139 & 0.297 & 0.266 & 0.016 \\
Belief entropy & 0.64 & 0.44 & 0.331 & 0.335 & 0.295 & 0.381 & 0.533 & 0.278 & 0.401 \\
\midrule
\rowcolor{rowBg} Online on all validation tasks & 1.00 & 1.00 & 0.008 & 0.009 & 0.001 & 0.005 & 0.012 & 0.000 & 0.000 \\
\bottomrule
\end{tabular}
\caption{Selector cost and test regret at $q = 0.5$. Cost measures GPU time and prompt tokens relative to full online validation, summed over both pools (shared passes share cost). Regret is the expected test loss of the pick minus the best candidate's. The selectors are the supplied-history offline curve across three lengths (or full length only), teacher-forced NLL of held-out expert demonstrations, questions with each informative outcome supplied twice, an online pilot on the first 27 to 75 of 150 validation tasks (matching the offline test's decision count), and three probes, the informative-action probability drop after four trap steps, the non-exploration probability then, and the negated empty-context answer entropy.}
\label{tab:selectors}
\end{table*}

\paragraph{Other selectors.} In Table~\ref{tab:selectors}, demonstration NLL ranks candidates inversely to online loss (Kendall $\tau$ $-0.45$ to $-0.10$). The online pilot fixes \env{faultloc} but has higher held-out regret than the offline test (0.024 against 0.016). Appendix~\ref{app:instrument} shows how the history length changes the ranking.

\paragraph{Prospective cheap selectors.} Two selectors failed. A ridge rule on three cheap validation features, applied at 10\% of the online compute to 18 held-out cells (OLMo~2 7B stages \citep{olmo2024olmo2}, vet \env{clinic}), had mean regret 0.018 against 0.016 for the offline test, which left little headroom. The own-action drop, which tracks DPT bandit test loss (Spearman 0.91), is negatively correlated with online test loss in fine-tuned \env{faultloc} ($-0.53$ [$-0.70$, $-0.37$] within seeds).

\subsection{BoxingGym}
\label{app:boxing}

\begin{table}[!t]
\centering
\footnotesize
\setlength{\tabcolsep}{1.8pt}
\begin{tabular}{@{}lcccccc@{}}
\toprule
 & & Kendall & \multicolumn{2}{c}{Online gap} & \multicolumn{2}{c}{Online split} \\
\cmidrule(lr){4-5}\cmidrule(lr){6-7}
Env. & Rel. & $\tau$ & mean [95\% CI] & $p$ & misr. & miss. \\
\midrule
\env{death proc.} & 0.99 & 0.56 & 0.00 (same) & 1.00 & 1.66 & 0.03 \\
\addlinespace[1.5pt]
\env{dugongs} & 0.93 & 0.61 & $-0.01$ [$-0.18$, 0.16] & 1.00 & 0.60 & 0.13 \\
\addlinespace[1.5pt]
\env{peregrines} & 0.99 & 0.56 & \textbf{0.37} [$-0.02$, 0.80] & 0.12 & 2.98 & 0.01 \\
\bottomrule
\end{tabular}
\caption{BoxingGym results on the 60 pooled test tasks (ten models), under the preregistered analysis with picks frozen on the full validation set. Table~\ref{tab:ledger} redoes both picks on resampled validation tasks instead, which gives 0.16 [$-0.09$, 0.65], $-0.01$ [$-0.20$, 0.16] and 1.34 [$-0.01$, 3.01] (positive in 51, 36 and 97\% of draws), and each label is the more cautious of the two. Rel.\ is split-half reliability of the offline score, Kendall $\tau$ is between offline and online test means, and Online gap is the online log-error ratio of the offline pick minus the online pick's (paired task bootstrap, marked `same' when both selectors pick the same model). $p$ is Holm-corrected, and Online split gives model means of misread and missing evidence. The best validation use scores $1 - \bar e_{\text{off}}/\bar e_{\text{zero}}$ are 0.75, 0.84 and 0.49.}
\label{tab:boxing}
\end{table}

\begin{table*}[!t]
\centering
\footnotesize
\setlength{\tabcolsep}{4.4pt}
\begin{tabular}{@{}lccccccccccc@{}}
\toprule
 & Format gate & \multicolumn{2}{c}{Tokens/episode (k)} & GPU & \multicolumn{2}{c}{\env{death process}} & \multicolumn{2}{c}{\env{dugongs}} & \multicolumn{2}{c}{\env{peregrines}} \\
\cmidrule(lr){3-4}\cmidrule(lr){6-7}\cmidrule(lr){8-9}\cmidrule(lr){10-11}
Model & reply/design/parse & online & offline & hours & Off. & On. & Off. & On. & Off. & On. \\
\midrule
\rowcolor{rowBg} Qwen3 4B & 1.00/1.00/1.00 & 23.1 & 10.1 & 0.20 & 1.94 & 1.78 & 0.37 & 0.61 & 3.81 & 3.39 \\
Qwen3 8B & 1.00/1.00/1.00 & 25.0 & 10.5 & 0.37 & 0.87 & 1.41 & 0.46 & \textbf{0.53} & 3.50 & 1.78 \\
\rowcolor{rowBg} Qwen3 14B & 1.00/1.00/1.00 & 22.8 & 9.4 & 0.23 & 1.33 & 1.05 & 0.43 & 0.64 & 2.54 & 3.85 \\
Qwen3 32B & 1.00/1.00/1.00 & 22.7 & 9.9 & 0.57 & \textbf{0.66} & \textbf{1.02} & \textbf{0.37} & \underline{0.52} & \textbf{2.65} & 1.53 \\
\cmidrule(lr){1-11}
\rowcolor{rowBg} Gemma 3 4B & 0.97/1.00/0.99 & 25.2 & 10.7 & 0.25 & 2.71 & 1.75 & 1.11 & 0.82 & 4.57 & 4.37 \\
Gemma 3 12B & 0.92/1.00/0.99 & 29.2 & 13.2 & 0.65 & 1.17 & \underline{0.91} & 0.49 & 0.54 & 3.26 & 1.51 \\
\cmidrule(lr){1-11}
\rowcolor{rowBg} Llama 3.2 3B & 0.99/1.00/1.00 & 29.1 & 9.8 & 0.19 & 2.17 & 3.03 & 1.67 & 1.42 & 4.56 & 4.86 \\
Llama 3.1 8B & 0.98/0.99/0.99 & 29.3 & 10.4 & 0.39 & 2.80 & 2.88 & 0.77 & 0.70 & 3.64 & 3.48 \\
\cmidrule(lr){1-11}
\rowcolor{rowBg} Phi-4 14B & 0.91/1.00/0.96 & 59.9 & 20.9 & 1.78 & 0.79 & 1.36 & -- & -- & 2.72 & \textbf{\underline{1.15}} \\
\cmidrule(lr){1-11}
OLMo 3 7B SFT & 0.96/0.72/1.00$^\dagger$ & 43.2 & 8.8 & 0.11 & -- & -- & -- & -- & -- & -- \\
\rowcolor{rowBg} OLMo 3 7B DPO & 0.97/0.98/0.99 & 38.6 & 8.6 & 0.26 & 2.47 & 1.72 & 0.72 & 0.86 & 4.25 & 3.98 \\
OLMo 3 7B Instruct & 0.87/0.91/0.98$^\dagger$ & 42.6 & 8.4 & 0.08 & -- & -- & -- & -- & -- & -- \\
\bottomrule
\end{tabular}
\caption{Every BoxingGym candidate. Format gate lists online validation rates of valid replies, designs and parsed answers ($^\dagger$ marks below 0.90, excluded). Tokens gives mean prompt plus completion tokens per validation episode, GPU hours counts server start plus all episodes, and Off.\ and On.\ report pooled test log-error ratio with supplied and own histories. Bold marks the offline (Off.) and online (On.) selectors' validation picks, and underline marks the best online test value per environment, so regret is a pick's distance to it. Dashes appear where OLMo~3 stages failed the gate and where Phi-4 failed the \env{dugongs} parse rule (0.86 online, 0.69 offline), though its imputed \env{dugongs} ratios (0.77, 0.69) would change neither pick.}
\label{tab:boxing_models}
\end{table*}

\paragraph{Protocol.} The harness reimplements BoxingGym's episode loop at the pinned commit (goal \emph{direct}, prior included, temperature 0, 512-token turns), stripping assistant thoughts so supplied and own histories match. Lotka-Volterra, emotion and moral machines were excluded before any data (no ground truth or exact model), survival after the pilot, and location finding is descriptive (multimodal posterior, approximate swap). IRT (random data barely help the Bayes reader), hyperbolic discounting (best use 0.04) and location finding (approximate posterior) failed the eligibility rules.

\paragraph{Metric and eligibility.} The log ratio adds $\epsilon$, 1\% of the median pilot zero-data Bayes error, to both errors of a squared-error goal and uses error-rate differences for 0/1 goals. An unparsed answer takes the Bayes reader's zero-data error. For squared-error goals let $e$ denote mean squared error over ten questions plus $\epsilon$. Then $\log(e^{\text{own}}_{\text{agent}}/e^{\text{rand}}_{\text{Bayes}}) = \log(e^{\text{own}}_{\text{agent}}/e^{\text{own}}_{\text{Bayes}}) + \log(e^{\text{own}}_{\text{Bayes}}/e^{\text{rand}}_{\text{Bayes}})$ splits the online score into own-history reading loss relative to the reference and a collection term. Subtracting the analogous logged score gives Decomposition~1. For squared-error goals the reference uses the predictive mean (rounded for integer outcomes). Neither term has a guaranteed sign under the log score. The evidence-use check requires the best use score to reach 0.25, and the Bayes-gain floor requires random data to cut the Bayes error by 20\%. Ties go to the smaller model. The online gap is tested one-sided over paired test tasks, Holm-corrected over eligible environments.

\paragraph{Benchmark problems the harness fixes or avoids.} Goals cache answers across resets and score later tasks against stale parameters, PyMC draws are unseeded, score direction differs by goal, one unparseable answer crashes an episode's scoring, and a malformed design crashes hyperbolic discounting. Moreover, the death-process question is overwritten before it states the query time, and outcome-balanced evaluation sets make the survival Bayes rule score exactly chance, so survival is excluded.

\paragraph{Further results.} On the 60 test tasks the \env{peregrines} online gap is only unconfirmed, as the offline pick switches to Qwen3 14B in 42\% of validation resamples. Both picks fail, so the redone pick fails in 93\% of resamples, and Phi-4 is the offline pick in fewer than 1\%. Kendall $\tau$ of the offline score with online test loss is 0.56 to 0.61 across environments. With two exceptions, the models' designs match random ones in Bayes value. Qwen3 14B (missing evidence 0.22 in \env{dugongs}, 0.17 in \env{peregrines}) and Llama 3.2 3B (up to 0.34) collect worse data than random designs, and missing evidence tracks the own-history deficit (Spearman 0.53, 0.73). Shuffling outcomes raises error in 56 to 90\% of model-environment cells, unlike LLM Bayesian-optimisation designers \citep{gupta2025llmbo}.

In replay, successive halving at 10\% of online evaluations uses 9 to 10\% of online tokens, against 40\% for the offline test, and cuts \env{peregrines} regret from 0.37 to 0.09. A-OPS with the offline score as prior reaches 0.02 there and 0.01 in \env{dugongs} (halving 0.06), on top of the offline test's cost. In \env{death process} every selector stays near 0.11.

\paragraph{Confirmatory test.} A separate protocol, fixed before any episode, froze the \env{peregrines} picks (Qwen3 32B and Phi-4), the harness, serving and metric, and ran both online on fresh tasks. The outcome is the per-task difference of online log-error ratios. The only hypothesis, $\delta > 0.10$ (one-sided $\alpha = 0.05$), had looks at 300, 600 and 1{,}000 tasks with O'Brien--Fleming boundaries \citep{obrien1979multiple} $z = 3.39$, 2.28 and 1.68 and a futility stop at a mean $\le 0.10$ (resampled power 0.87 at 0.25, type I error 0.043). At the first look (300 tasks, none excluded) the mean was 0.54 (s.d.\ 1.79), $Z = 4.28$, repeated lower bound 0.19, so the study stopped for efficacy. Under stagewise ordering the median-unbiased estimate is 0.54, with one-sided 95\% lower bound 0.37 and $p = 1 \times 10^{-5}$. The median is 0.35, the 20\% trimmed mean 0.42, and Qwen3 32B is worse on 60\% of tasks.

\paragraph{One typical task.} Figure~\ref{fig:trace} shows the confirmatory task with the median difference between the two picks. Qwen3 32B reaches a mean squared error of about 1{,}100, against 750 for Phi-4. Its largest error is at time 1.1, when asked twice it answers 250 and 340 to the same input, while Phi-4 answers 242 both times. Phi-4's own largest miss is at time 1.5 (294 against 353). Across tasks, Phi-4 is better on 60\% of the 299 where both models gave a parsable answer, and the median difference is 0.38, against the test's mean of 0.54.

\paragraph{Own versus supplied experiments.} Phi-4, Gemma~3 12B, Qwen3 32B and Qwen3 8B have lower reading loss relative to the reference on their own experiments than on supplied random ones (by more than 1), although the Bayes reader values both datasets almost equally, whereas Qwen3 14B goes the other way. From supplied to own data, the log-error ratio falls by 1.1 for the offline pick, Qwen3 32B, and by 1.6 for the online pick, Phi-4.

\paragraph{Deviations.} (D1) For the first two models, pooled validation and test means were displayed before eligibility was computed, although no analysis choice remained open. (D2) The second test block was specified before any test statistic, with block-1 and block-2 online gaps equal to 0.08 and 0.67 in \env{peregrines} (Holm $p$ 0.77, 0.06) and 0.12 and $-0.13$ in \env{dugongs}.

\subsection{DiscoveryWorld}
\label{app:dw}

\paragraph{Design.} An evaluator is more likely to hold logs of other agents' runs than random experiments. In DiscoveryWorld \citep{jansen2024discoveryworld} an agent walks a simulated laboratory, measures objects and commits to a discovery. We use the four Easy themes that end in a categorical decision. Four models (Phi-4, Gemma~3 12B, Qwen3 14B and 32B) cross three harnesses for twelve candidates. Online loss is one minus procedural progress, as success sits near its floor.
Offline, a candidate reads a history and picks the decision as multiple choice. In the confirmatory test the histories come from \emph{other agents' runs}. Each model's online run is cut before any decision and shown to all candidates. Scripted controls show an \emph{expert} who measures every option, or a \emph{noisy expert} with shuffled measurements. Picks were frozen on 80 validation tasks and tested on 80 new tasks (Appendix~\ref{app:dw}).

\begin{figure*}[!t]
\centering
\includegraphics[width=\textwidth]{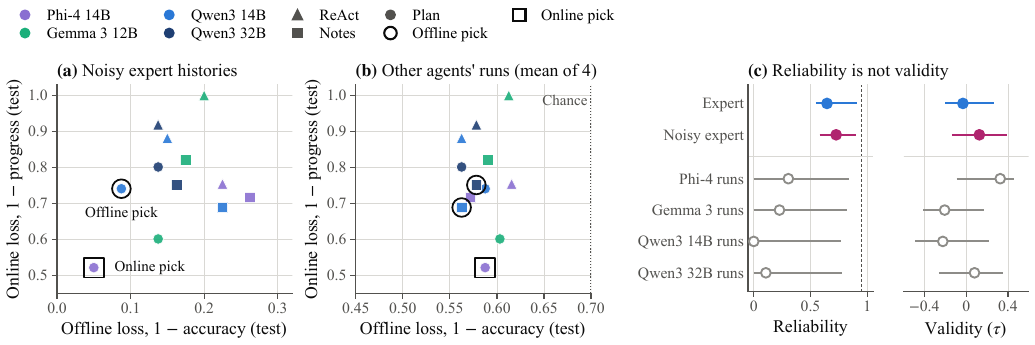}
\caption{In DiscoveryWorld, other agents' runs cannot rank the agents, and reliable noisy expert histories pick a worse one at a near-tie. (a, b) Offline against online test loss for the twelve candidates under noisy expert histories (a) and the mean of the four histories from other agents' runs (b). In (b), two offline picks coincide with the online pick, leaving two separate circles. (c) Split-half reliability and Kendall $\tau$ with online test loss for each offline history (task-bootstrap 95\% CIs), with the online score's reliability dashed and hollow markers for offline scores that do not separate candidates on validation.}
\label{fig:dw}
\end{figure*}

\paragraph{Other agents' runs cannot rank the candidates.} Online, the candidates differ clearly (permutation $p = 0.0005$), and Phi-4 with \emph{plan} is the online pick and the best test candidate. Most other agents' runs lack the measurements that identify the answer, so no score from them separates the candidates on validation (Table~\ref{tab:dw}, Figure~\ref{fig:dw}).

\paragraph{Clean evidence ranks better than noisy evidence.} Expert histories mostly pick the online pick. Noisy expert histories hold the same measurements yet pick Qwen3 14B with \emph{plan}, which leads Phi-4 offline by only one validation task. This pick stays the same in only 52\% of validation resamples. The unconfirmed failure is therefore a near-tie, and our abstention rule removes it (Section~\ref{sec:instrument}).

\paragraph{Mechanism.} Unlike in BoxingGym, online loss here tracks collection, with $\tau = 0.82$ against missing decisive measurements. The noisy-expert pick collects sufficient evidence 0.20 [0.10, 0.30] less often than the online pick, yet reads expert histories as well.

\paragraph{Benchmark and harness.} DiscoveryWorld \citep{jansen2024discoveryworld} (Apache 2.0) runs at a pinned commit under Easy difficulty with unmodified scenarios and scorers. Combinatorial Chemistry, Reactor Lab, Lost in Translation and Rocket Science were excluded before any data because their ending is not one categorical decision read from measurements. Seeds pass five model-free gates (one correct option, every scripted logger runs, every expert action succeeds, the rule-based reader recovers the answer from the expert history, and the reference solution reaches task success through the harness). All 580 scanned seeds passed, and each split takes the first 20 per theme. Models are served by vLLM 0.32 with FP8 weights, a 16{,}384-token context, temperature 0 and Qwen3 thinking off. Online replies are capped at 220 tokens under \emph{react} and \emph{plan} and at 360 under \emph{notes}, and offline answers at 512 tokens, after a 360-token notes step under \emph{notes}.

\paragraph{Offline question and histories.} The option order is a fixed shuffle per task, the last \texttt{Answer: <letter>} counts, and an unparsed answer is wrong (0.4 to 13.5\% of a candidate's test answers). Histories show actions and observations, never thoughts, end before the step that completes the task, and are capped at 24{,}000 characters (none was shortened). The rule-based reader applies one fixed rule per theme. Other agents' runs identify the answer in 40, 34, 20 and 18\% of test tasks for Phi-4, Gemma~3 12B, Qwen3 14B and Qwen3 32B, while expert histories show 8 to 14 steps and noisy expert histories 20 to 35.

\paragraph{Protocol.} The protocol fixed hypotheses, evidence labels, eligibility and the analysis code. A pilot on separate seeds fixed the primary outcome (progress, because mean pilot success was 0.03), the task count (20 per theme, from an 11 GPU-hour budget) and a prompt-format fix. Scripted partial and random loggers gave histories at chance or ceiling in the pilot, so other agents' runs replaced them before any validation episode. Selection is pooled over themes, and exact ties share the pick. A pick's online gap is tested one-sided with Holm correction within each family (four histories from other agents' runs, two controls) and read with the labels of Section~\ref{sec:protocol} at the 0.10 threshold. Eligibility requires the online validation range to reach 0.10 with a permutation $p < 0.05$ (candidate labels shuffled within task). Applying the same test to each offline score decides whether it separates the candidates, and a positive online gap under a score that does not is labelled a tie. Simulations of the whole rule gave a false \emph{confirmed failure} in at most 1 of 300 studies when offline and online rankings agree.

\paragraph{Further results.} Figure~\ref{fig:dw} plots offline against online test loss and the reliability of each history. Online, the validation range is 0.48 with reliability 0.95, while only 18 to 40\% of other agents' runs hold measurements identifying the answer and no such history exceeds test reliability 0.31. Success, the secondary outcome, is not eligible (validation range 0.05, $p = 0.25$), so every success test reads not found (wide). The preregistered analysis froze the picks made on the full validation set and resampled only test tasks. It gives online gaps of 0.00, 0.17 [0.11, 0.23], 0.00 and 0.23 [0.17, 0.29] for the four histories from other agents' runs (Phi-4, Gemma~3 12B, Qwen3 14B, Qwen3 32B), 0.00 for the expert and 0.22 [0.16, 0.28] for the noisy expert (Holm $p \le 0.0004$ when nonzero), which would label the noisy expert a confirmed failure. Table~\ref{tab:dw} redoes both picks on resampled validation tasks, the common analysis of Section~\ref{sec:protocol}. The noisy-expert online gap is then positive in 81\% of draws and the online gap under other agents' runs in 51 to 100\%, while the online selector picks Phi-4 with \emph{plan} in more than 99.9\% of draws, and each label is the more cautious of the two. By theme, the frozen noisy-expert pick's online gap is 0.32, 0.24, 0.03 and 0.29 (Proteomics, Archaeology Dating, Space Sick, Plant Nutrients), where in Space Sick the \emph{plan} runs almost never identify the answer (0 to 15\%).

\begin{table}[!t]
\centering
\footnotesize
\setlength{\tabcolsep}{3pt}
\begin{tabular}{@{}lcc@{}}
\toprule
Prediction & Estimate [95\% CI] & Outcome \\
\midrule
Other runs above empty history & 0.13 [0.08, 0.18] & held \\
Noisy expert above other runs & 0.42 [0.37, 0.47] & held \\
Expert above noisy expert & 0.07 [0.05, 0.10] & held \\
Other runs separate candidates & none of four & failed \\
Own-history advantage & $-0.02$ (pooled) & failed \\
\bottomrule
\end{tabular}
\caption{DiscoveryWorld predictions fixed in the protocol. The first three compare offline accuracy between history types. For the own-history advantage, every model's interval covers 0.}
\label{tab:dw_pred}
\end{table}

\paragraph{Predictions and replay.} Accuracy rises with evidence as the protocol predicted (Table~\ref{tab:dw_pred}), and other agents' runs that identify the answer are still read 0.14 [0.08, 0.19] worse than expert histories. Replayed successive halving over 200 task orders has regret 0.008 at 10\% and 0 at 25\% of validation evaluations, whereas uniform allocation at 10\% has 0.035. A-OPS at 10\% depends on which history supplies its prior, with regret 0.005 for Phi-4, 0.004 for Qwen3 14B, 0.03 to 0.08 for the noisy expert, Gemma~3 12B and the expert, and 0.19 for Qwen3 32B, against 0.055 with a flat prior. Repeating the first three validation tasks per theme changed online success in 2.8\% of episodes (mean absolute progress change 0.11) and offline correctness in 7.0\% of questions.

\paragraph{Stronger collector.} A planned extension with gpt-oss-120b as collector stopped after its smoke test on the 20 pilot tasks failed the go criterion (best progress 0.57 against 0.51 for the main pool with a $+0.10$ gate, success 0.15 with a 0.20 gate). Its \emph{plan} runs identified the answer as often as those of Phi-4 and Qwen3 32B (50\%).

\section{Reliability and Selection Analyses}
\label{app:instrument}

\begin{figure*}[!t]
\centering
\includegraphics[width=\textwidth]{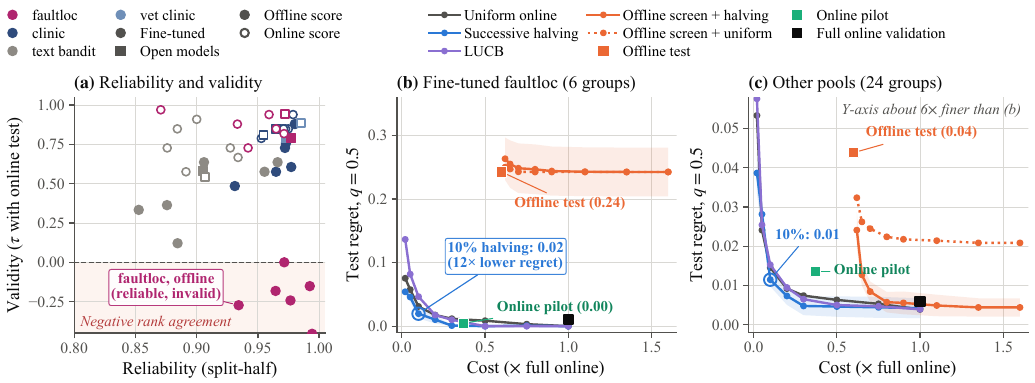}
\caption{Reliability does not guarantee valid selection. Exploratory re-analysis. (a) Split-half reliability against Kendall $\tau$ with online test loss at $q = 0.5$, for groups with at least 12 candidates. (b, c) Mean test regret over 100 task-order resamples, replayed from saved losses, against the share of online task evaluations. The offline test sits at its measured share of online GPU time. Successive halving at 10\% of evaluations costs 8 to 9\% of online GPU time (Section~\ref{sec:instrument}).}
\label{fig:instrument}
\end{figure*}

\begin{figure*}[!t]
\centering
\includegraphics[width=\textwidth]{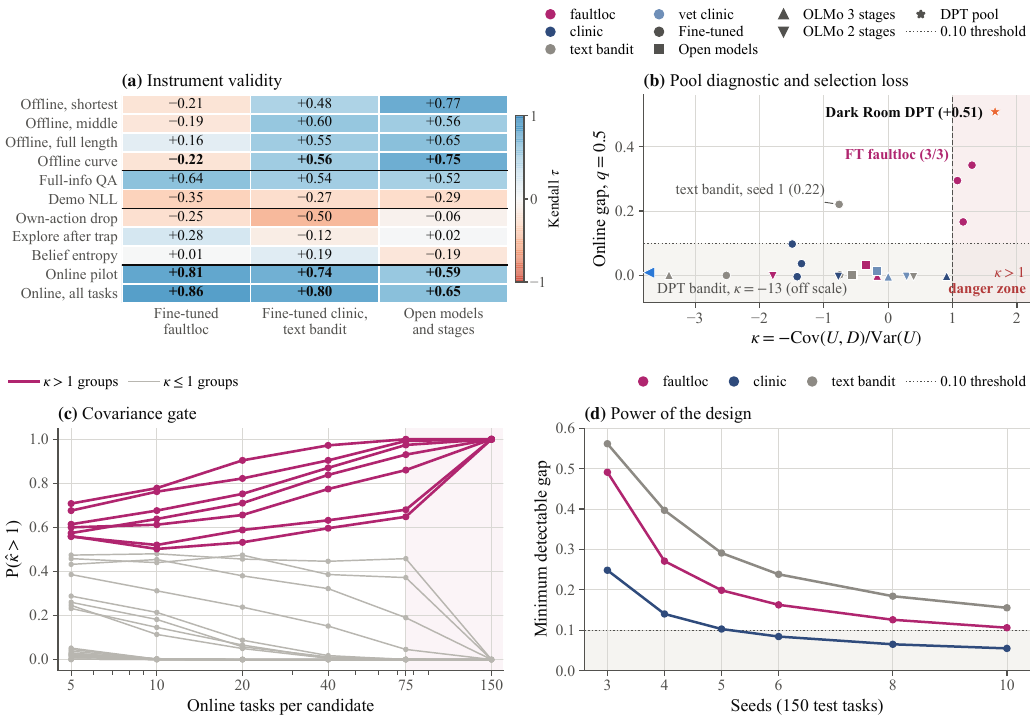}
\caption{(a) Mean Kendall $\tau$ between validation scores and online test loss at $q = 0.5$, over six fine-tuned \env{faultloc} seeds, 12 other fine-tuned seeds and 12 open-model and stage groups, with bold rows marking the compared selectors. (b) Covariance diagnostic $\kappa = -\mathrm{Cov}(\Uoff,\Def)/\mathrm{Var}(\Uoff)$ ($\kappa > 1$ when offline and online loss are negatively associated) against online gap for 30 LLM groups and two DPT pools (seed-averaged candidates, online terminal loss). (c) P($\hat\kappa > 1$) per group from 500 draws of $n$ validation tasks per candidate. (d) Minimum detectable online gap at 80\% power and two-sided $\alpha = 0.05/3$.}
\label{fig:instrument_app}
\end{figure*}

\paragraph{Reliability.} Reliability is the Spearman-Brown-corrected Spearman correlation of candidate scores on regime-stratified random validation halves (200 splits). In fine-tuned \env{faultloc}, online validation has reliability 0.87 to 0.97, and demonstration NLL has 0.90 to 1.00 across groups with validity $\tau$ from $-0.64$ to 0.03. Three-candidate groups are excluded from Figure~\ref{fig:instrument}a (their rank correlation takes four values).

\paragraph{Where the error lives.} Since picks are made on validation tasks, the offline pick's online gap at test frequency $q$ is $q\,\Delta_{\text{rare}} + (1 - q)\,\Delta_{\text{common}}$ with per-regime gap $\Delta$. In fine-tuned \env{faultloc} $\Delta_{\text{rare}}$ is 0.17 to 0.63 and $|\Delta_{\text{common}}| \le 0.012$, and this line reproduces the three test splits of all 30 groups within 0.055 (mean 0.008). There, short and middle-length histories have mean $\tau$ of $-0.21$ and $-0.19$, whereas full-length histories ($+0.16$) and full-information questions ($+0.64$) are positive despite a poor top pick (regret 0.20). Every supplied-history variant agrees with online loss in the open-model and stage pools ($\tau$ 0.56 to 0.77).

\begin{table*}[!t]
\centering
\footnotesize
\setlength{\tabcolsep}{5pt}
\begin{tabular}{@{}lccccccc@{}}
\toprule
Logger & Online gap & 95\% CI & Seeds $\ge 0.10$ & Regret & Kendall $\tau$ & Reliability & Online gap, full-length \\
\midrule
\multicolumn{8}{@{}l}{\emph{Dark Room DPT (5 seeds)}} \\
search (main) & 0.51 & [0.50, 0.52] & 5/5 & 0.51 & $-$0.21 & 1.00 & 0.51 \\
random & 0.00 & [0.00, 0.00] & 0/5 & 0.00 & 0.48 & 0.99 & 0.01 \\
Q-learner & 0.00 & [0.00, 0.00] & 0/5 & 0.00 & 0.31 & 0.98 & 0.12 \\
mixed & 0.02 & [$-$0.02, 0.06] & 0/5 & 0.02 & 0.12 & 0.99 & 0.47 \\
\addlinespace[2pt]
\multicolumn{8}{@{}l}{\emph{Fine-tuned \env{faultloc} (6 seeds)}} \\
uniform (main) & 0.24 & [0.15, 0.33] & 6/6 & 0.25 & $-$0.22 & 0.97 & 0.19 \\
info-gain & 0.00 & [$-$0.03, 0.03] & 0/6 & 0.01 & 0.75 & 0.98 & 0.01 \\
greedy & 0.24 & [0.12, 0.35] & 5/6 & 0.24 & $-$0.26 & 0.99 & 0.23 \\
mixed & 0.13 & [0.03, 0.24] & 3/6 & 0.14 & 0.28 & 0.83 & 0.06 \\
\addlinespace[2pt]
\multicolumn{8}{@{}l}{\emph{Fine-tuned \env{clinic} (6 seeds)$^\dagger$}} \\
uniform (main) & 0.06 & [0.01, 0.11] & 1/6 & 0.07 & 0.67 & 0.97 & 0.09 \\
info-gain & 0.00 & [$-$0.02, 0.01] & 0/6 & 0.01 & 0.69 & 0.99 & 0.01 \\
greedy & 0.21 & [0.10, 0.33] & 5/6 & 0.22 & $-$0.26 & 0.75 & 0.103 \\
mixed & 0.02 & [$-$0.01, 0.05] & 0/6 & 0.03 & 0.70 & 0.99 & 0.05 \\
\addlinespace[2pt]
\multicolumn{8}{@{}l}{\emph{Fine-tuned \env{text bandit} (6 seeds)$^\dagger$}} \\
uniform (main) & 0.09 & [$-$0.05, 0.22] & 2/6 & 0.09 & 0.44 & 0.90 & 0.11 \\
info-gain & 0.05 & [$-$0.07, 0.17] & 1/6 & 0.05 & 0.57 & 0.90 & 0.00 \\
greedy & 0.12 & [0.04, 0.20] & 3/6 & 0.12 & 0.59 & 0.54 & 0.15 \\
mixed & 0.098 & [$-$0.05, 0.25] & 2/6 & 0.099 & 0.60 & 0.94 & 0.02 \\
\bottomrule
\end{tabular}
\caption{Logger sweep at $q = 0.5$ (exploratory). Online gap is the expected test loss of the logger's pick minus the online pick's, with $t$ intervals over seeds. Regret is measured against the best test candidate, and $\tau$ and reliability use the length-averaged score. $^\dagger$Controls failed here, so compare only info-gain, greedy and mixed.}
\label{tab:logger}
\end{table*}

\paragraph{Logger sweep.} We scored all 45 Dark Room checkpoints and 72 fine-tuned checkpoints (six seeds) on the validation tasks under new loggers that never depend on a candidate, and read every test loss from the existing files. In Dark Room, \emph{random} takes uniform actions, \emph{Q-learner} uses the first ten episodes of the tabular teachers, and \emph{mixed} makes each episode a search tour or a uniform one independently. In the text environments, \emph{info-gain} is the exact-Bayes information-gain collector at $q = 0.5$, \emph{greedy} is the greedy Bayes expert at $q = 0.05$ with $\epsilon = 0.2$, and \emph{mixed} is the info-gain collector with $\epsilon = 0.5$. Rescoring with the original loggers reproduced the saved scores in Dark Room and \env{faultloc}. In \env{clinic} and \env{text bandit} per-task scores shifted slightly (by at most 0.04), so we compare those environments only among the new loggers. Loggers disagreed on the pick in 21 of 23 groups, and in 20 of them some logger's pick exceeded 0.10.

\paragraph{Parallel-forms reliability.} The mean Spearman correlation of candidate scores over logger pairs (new loggers only in \env{clinic} and \env{text bandit}) averages 0.62 in Dark Room, 0.18 in \env{faultloc}, 0.09 in \env{clinic} and 0.82 in \env{text bandit}, against split-half reliability of 0.90 to 1.00 under the main logger. It does not track online gap (Spearman 0.23 with the main logger's online gap over the 11 Dark Room and \env{faultloc} groups, $-0.08$ with the largest online gap over all 23), and in \env{text bandit} the new loggers agree (0.72 to 0.91) yet one of their picks has an online gap above 0.10 in four of six seeds.

The loggers differ mainly in short histories (Table~\ref{tab:logger}, last column). With full-length histories only, Dark Room online gap stays at 0.47 under the mixed logger and 0.12 under Q-learner, against 0.009 under random. One untested explanation is that short histories leave a continuation episode that requires searching, which lets a low-coverage logger measure some collection. The greedy logger leaves \env{faultloc} at 0.24 and gives 0.21 in \env{clinic} (five of six seeds above 0.10 in each), and in \env{faultloc} it again favours answer-only checkpoints. The mixed logger fails in three of six \env{faultloc} seeds, each time picking an answer-only checkpoint. The logger choice is post hoc, so the intervals in Table~\ref{tab:logger} are descriptive, and the only test is the prospective one below.

\paragraph{Prospective test on new seeds.} Before any result from fine-tuned seeds 3 to 5 was read, we fixed two predictions made from the 72 groups of seeds 0 to 2 (three environments, four loggers, length-averaged and full-length scores). The first is a logistic failure rule on two validation-only features of a group, the median missing evidence $\mathrm{median}_i \Def_{\text{miss},i}$ (Decomposition~1, negative when the logger is less informative than the candidates' own histories) and the spread ratio $\log(\mathrm{sd}_i \Def_{\text{miss},i} / \mathrm{sd}_i \Uoff_i)$. It was fitted once, with in-sample AUC 0.79 and leave-one-seed-out AUC 0.68. The second labels each of the 24 environment, logger and score cells as failing if its mean online gap reached 0.10 (8 cells). We then ran the three new loggers on the 36 new checkpoints. On the 72 new groups (29 failing) the fixed rule reached AUC 0.77, with a 95\% cluster-bootstrap interval over environment and seed of [0.68, 0.89], so the criterion (lower end above 0.5) is met. It under-predicted the failure rate (mean prediction 0.29, observed 0.40, calibration slope 0.70). Cell labels matched in 17 of 24 cells (one-sided permutation $p = 0.027$, Spearman 0.83 between old and new cell means), including every uniform and greedy \env{faultloc} cell. Four of the seven misses lie within 0.003 of the threshold. The others are mixed \env{faultloc} with the length-averaged score (0.06 before, 0.21 now), greedy \env{text bandit} with the length-averaged score (0.097, 0.14) and greedy \env{clinic} with full-length histories (0.13, 0.08). Among the 43 new groups whose offline pick differed from the online pick, the predicted larger penalty, reading or information, matched in 30.

\paragraph{Pick stability.} We resample each group's validation tasks 2{,}000 times (stratified by regime or theme) and redo both picks. The online selector's pick is about as stable in the DPT and fine-tuned pools (mean 0.89 against 0.85) and far more stable in DiscoveryWorld (1.00 against 0.41 to 1.00). Low top-1 stability does not imply a safe pick. In fine-tuned \env{text bandit} seed 1 the offline pick is stable in only 37\% of draws, yet every draw fails, because each of its four frequent picks fails.

\paragraph{Top-1 stability.} Over validation resamples the offline pick stays the same in a median 92\% of draws. In \env{peregrines} and for the DiscoveryWorld noisy expert it stays in only about half of them, although both rankings are reliable (Table~\ref{tab:ledger}). Confirmed or replicated failures are at least as stable as the pick. Redone offline picks fail in nearly every draw for Dark Room, \env{faultloc} and \env{peregrines}, because the test wavers between candidates that all fail. A near-tie rule keeps the Dark Room, \env{peregrines} and four of six \env{faultloc} failures (Appendix~\ref{app:instrument}).

\paragraph{Top-3 stability.} Top-3 stability is about 90\% or higher outside DiscoveryWorld runs of other agents (minimum 89.6\%).

\paragraph{Near-tie abstention.} For each group the offline pick $i^\star$ is the argmin on the full validation split. Over 2{,}000 validation bootstraps (stratified by regime or theme), a rival $j$ is tied with $i^\star$ if it scores at least as well in at least 5\% of draws, and the selector abstains if any rival is tied. Online gap uses frozen full-validation picks on the primary test split. Of 19 groups with online gap at least 0.10, the rule abstains in 10, and of 21 groups without, in 11. It never abstains in Dark Room (online pick tied in no seed). In \env{faultloc} it abstains in seeds 0 and 2, yet in five of six seeds every candidate tied with the pick fails. In BoxingGym \env{peregrines} the tie set is Qwen3 32B and 14B, both failing. In DiscoveryWorld the noisy-expert pick is tied with three rivals including the online pick (40\% of draws), so that failure is a near-tie, as are the \env{clinic} failures (seeds 1 and 5) and the failure under Gemma~3's runs. With 30 to 80 validation tasks the rule abstains in every BoxingGym and DiscoveryWorld group.

\paragraph{Safety certificate.} The shift of candidate $i$ is estimated as $\hat\delta_i = n^{-1}\sum_\tau |\ell_{\text{own}}(\tau) - \ell_{\beta}(\tau)|$ over the $n$ validation tasks, whose expectation $\mathbb{E}|\ell_{\text{own}} - \ell_{\beta}|$ bounds $|\Def_i|$ for any integrable loss (Appendix~\ref{app:proofs}). Even without adding sampling margins, rival $j$ is ruled out only if $\hat\Uoff_j - \hat\Uoff_{i^\star} > \hat\delta_{i^\star} + \hat\delta_j$. DiscoveryWorld is excluded, as its offline loss (answer error) differs from its online loss (one minus progress). No pick is certified, and only 2 of 346 rivals are ruled out across the 34 groups. On 0 to 1 losses the median pick shift is 0.24 (range 0.00 to 0.56) and the median largest shift in a pool 0.47, against offline leads over the runner-up with median 0.004. In BoxingGym the leads are 0.03 to 0.07 log units against pick shifts of 0.47 to 1.63. The paired estimate is an upper bound that loosens when single-task losses are noisy, yet it is tight where $|\Def|$ is large, as in Dark Room (0.535 against 0.536). The largest lead on 0 to 1 losses is 0.12, and the pick's actual $|\Def|$ (median 0.14) exceeds its lead in 29 of 31 groups.

\paragraph{Adaptive selection.} All adaptive results are replays from saved losses. For Table~\ref{tab:adaptive}, replay uses 100 random orders of each candidate's 150 validation tasks per budget, a share of $K \times 150$ evaluations. Successive halving splits the budget over $\lceil \log_2 K \rceil$ rounds, keeping the better half on a shared task order. LUCB samples the empirical best and its strongest challenger with Hoeffding bounds ($\delta = 0.1$). Screening keeps the offline top half before halving or top quarter before uniform allocation (offline cost 0.60). Regret is the pick's test loss at $q = 0.5$ minus the best candidate's.

\paragraph{Replay uncertainty.} For Table~\ref{tab:adaptive}, we compute regret for each group and selector averaged over 100 replay orders. We enumerate all $6^6$ ordered bootstrap samples of six training seeds, keeping each seed's three environments and all methods together. Each draw averages the six \env{faultloc} values separately from the other 24 groups (12 fine-tuned and 12 fixed open-model or stage groups). The 2.5 and 97.5 percentiles describe variation across training seeds conditional on evaluation tasks, replay averages and fixed pools. These exploratory intervals have only six independent seeds and omit task and model-pool uncertainty. The paired mean difference for halving minus uniform in \env{faultloc} is $-0.011$ [$-0.020$, $-0.003$], without correction for multiple comparisons.

Halving at 10\% uses 9.0\% of full online GPU time and 9.3\% of tokens in \env{faultloc} (8.5\% and 9.3\% elsewhere in Table~\ref{tab:adaptive}). Screening first excludes the best candidates in \env{faultloc}, leaving 0.248 regret at this budget.

A-OPS \citep{konyushkova2021aops} puts a Gaussian process over the candidates with the offline score as prior mean and a Mat\'{e}rn kernel on the root-mean-square difference of two candidates' per-task offline losses, refits its hyperparameters by marginal likelihood every 25 tasks and samples one task at a time by the GP-UCB bound. Both variants use the same offline kernel. Changing the flat prior to the offline mean increases regret in \env{faultloc} until half of the evaluations are spent, while elsewhere it helps slightly. The flat-prior control holds the kernel fixed and assumes the logs are already scored. Both variants require the same offline work from scratch. Other methods that combine a biased proxy with online samples \citep{yang2025lucbh,ao2026baijudges} or rank adaptively \citep{gu2026serpant} face the same risk when the proxy is invalid.
Candidate $i$ is charged its measured GPU seconds and prompt tokens per task, $c_i$, so giving $n_i$ tasks costs $\sum_i n_i c_i / \sum_i 150\, c_i$. Per-task GPU time differs up to 3.3-fold in \env{clinic} and \env{faultloc} and 17-fold in \env{text bandit}. Halving needs $\lceil \log_2 K \rceil$ sequential rounds and about $2K$ model loads, uniform allocation one round and $K$ loads. In BoxingGym, at 10\% of the evaluations, halving has regret 0.13 against 0.11 for the offline pick in \env{death process} and 0.06 against 0.00 in \env{dugongs}. Halving also doubles the number of server starts, a cost that token counts hide.

\paragraph{Covariance diagnostic.} Since $\Lon = \Uoff + \Def$, the pool statistic $\kappa = -\mathrm{Cov}(\Uoff,\Def)/\mathrm{Var}(\Uoff)$ exceeds 1 exactly when offline and online loss are negatively associated across a pool. It holds in the six \env{faultloc} seeds, one \env{text bandit} seed (online gap 0.28) and two Dark Room seeds, and in no BoxingGym environment, including \env{peregrines} ($-0.26$, Figure~\ref{fig:instrument_app}b). A pool statistic cannot see a trade-off between two strong models at the top of the ranking, so it misses \env{peregrines}, the open-model \env{faultloc} pick and a \env{text bandit} seed with online gap 0.22. Detecting a failure this way also costs more than avoiding it. From 75 online tasks per candidate, half the online budget, $\hat\kappa > 1$ flags the \env{faultloc} seeds with probability only 0.65 to 0.99, and three-candidate pools give false flags in up to 47\% of draws (Figure~\ref{fig:instrument_app}c).

\paragraph{Power.} Between-seed variation is 84 to 98\% of the variance of a seed's mean effect (Figure~\ref{fig:instrument_app}d). Power uses the paired seed means of the primary effect, estimates the between-seed component as the variance of seed means minus within-seed task variance over task count, and follows the noncentral $t$ with $k - 1$ degrees of freedom. A Holm-corrected seed-level $t$ test at 80\% power detects \env{faultloc} effects above 0.48 with three seeds and 0.16 with six (power at the observed effect 0.33 and 0.99), ignoring the sequential correction of the seed extension. Doubling the test tasks shifts the six-seed value by under 0.01.

\section{Reproducibility}
\label{app:repro}

Protocols for the main studies fix hypotheses, thresholds and splits before test data are read. The main experiments ran on one RTX PRO 6000 (96\,GB) and took 37.1 GPU-hours in total, with 12.1 on DPT training and 5.5 on evaluation, 6.6 on LLM fine-tuning and 2.6 on evaluation with vLLM, 5.1 on BoxingGym and 0.5 on its confirmatory test, and 4.7 on DiscoveryWorld. The public repository at \url{https://github.com/kyrozepto/offline-agent-selection} holds code, configurations, the pinned benchmark commits with all harness fixes, the study protocols with deviation logs and per-task outputs.

\end{document}